\documentclass[11pt]{article}
\usepackage[a4paper,margin=1in]{geometry}
\usepackage[T1]{fontenc}
\usepackage{lmodern}
\usepackage[utf8]{inputenc}
\usepackage[numbers,sort&compress]{natbib}
\usepackage{algorithm}
\usepackage{algpseudocode}
\usepackage{amsmath}
\usepackage{amssymb}
\usepackage{booktabs}
\usepackage{multirow}
\usepackage{graphicx}
\usepackage{threeparttable}
\usepackage{float}
\usepackage{authblk}
\usepackage[hidelinks]{hyperref}

\title{GRAFT: Graph-Propagated Transduction for Training-Free Cross-Domain Few-Shot Segmentation\thanks{Code is available at \url{https://github.com/hussni0997/GRAFT}.}}
\author[1]{Hussni Mohd Zakir}
\author[1,2]{Eric Tatt Wei Ho\thanks{Corresponding author: \texttt{hotattwei@utp.edu.my}}}
\affil[1]{Department of Electrical \& Electronics Engineering, Universiti Teknologi PETRONAS, 32610 Seri Iskandar, Perak, Malaysia}
\affil[2]{Center for Intelligent Signal \& Imaging Research (CISIR), Universiti Teknologi PETRONAS, 32610 Seri Iskandar, Perak, Malaysia}
\date{}

\begin{document}
% Float placement: the defaults allow too few floats per page for a paper
% with three full-width floats in one section, which pushed Fig. 3 past the
% bibliography.
% cas-sc is a SINGLE-column class. The starred float forms (figure*, table*) are for
% two-column documents; in a one-column document they go through LaTeX's double-float
% queue, which forbids h/b placement and characteristically flushes every float to the
% end of the document. Map them onto the unstarred forms so this cannot happen,
% whatever a figure file says.
\makeatletter
\if@twocolumn\else
  \renewenvironment{figure*}[1][tbp]{\@float{figure}[#1]}{\end@float}
  \renewenvironment{table*}[1][tbp]{\@float{table}[#1]}{\end@float}
\fi
\makeatother

\setcounter{topnumber}{3}
\setcounter{totalnumber}{4}
\renewcommand{\topfraction}{0.9}
\renewcommand{\textfraction}{0.07}
\renewcommand{\floatpagefraction}{0.75}

\maketitle

\begin{abstract}
Self-supervised Vision Transformers such as DINOv3 learn rich, general-purpose
features, yet transferring them to cross-domain few-shot segmentation (CD-FSS) remains
difficult. We argue that domain shift does not degrade these features uniformly.
Segmenting a query from a support example requires two abilities: \emph{correspondence}
between two images, and \emph{coherence} within one. The first must reconcile two
distributions and is what the domain gap attacks; the second is computed inside a single
image and survives. Existing training-free methods route their prediction through the
fragile signal at every stage. We propose GRAph-propagated Few-shot Transduction
(GRAFT), which asks cross-image correspondence only for an initial estimate and leaves
the decision to the query's own structure. Support prototypes supply a dense score field
over query patches, a region class scoring stage sharpens it with first- and
second-order alignment to each class's support statistics, and seeded label propagation
diffuses the field over a graph of the query's \emph{own} patch affinities. Averaging
$70.97$ and $76.19$ mIoU at 1- and 5-shot across four target domains, GRAFT is the
strongest training-free CD-FSS method reported. It attains the best 1-shot average of
any method in our comparison, including those that retrain on the target, and the best
result on DeepGlobe at both shot counts. We further evaluate GRAFT in the multi-class
($N$-way) setting, where it degrades far more gracefully with the number of prompted
classes than the published curves on COCO-20$^i$, and we report the first $N$-way
results we are aware of on the cross-domain targets.
\end{abstract}

\noindent{\raggedright\textbf{Keywords:} Few-Shot Semantic Segmentation; Cross-Domain Segmentation; Training-free Adaptation; Label Propagation; Vision Foundation Model; Multi-Class Segmentation\par}

% Main text
\section{Introduction}
\label{sec:intro}

Segmenting a query image from a handful of annotated examples asks a frozen
backbone for two different things. The first is \emph{correspondence between
images}: the claim that a region here is the same category as a region there. The
second is \emph{coherence within an image}: the claim that these pixels belong
together and those do not. Domain shift does not damage the two equally. A DINOv3
\cite{Simeoni2025DINOv3} backbone that has never seen a dermoscopic image will
struggle to recognise that a lesion in one photograph is the same category as a
lesion in another; but within either photograph it still groups the lesion's pixels
together and separates them from skin, because that judgement is computed entirely
within a single sample and never has to bridge two distributions. Existing
training-free cross-domain few-shot segmentation (CD-FSS) methods rest almost
entirely on the first ability. This paper argues they should be resting on the
second.

Few-shot segmentation exists because pixel-level annotation is expensive, and
prohibitively so in the specialised domains where segmentation is most useful:
medical imaging, remote sensing, industrial inspection. The field's response has
been to transfer a model trained on abundantly annotated natural images and adapt
it from a handful of target examples
\cite{Wang2020PANet:Alignment, Zhang_2019_CVPR, Shaban2017One-ShotSegmentation}.
That response was shaped by the representations available at the time: because
features were not by themselves rich enough to support dense prediction on a novel
category, the matching mechanism had to be learned, and it was learned by
meta-training over thousands of simulated episodes drawn from base classes.

Vision foundation models changed the terms of the problem. Features rich enough to
support dense prediction out of the box made it possible to drop meta-training
altogether, and a line of training-free methods now matches or beats trained
pipelines by matching frozen features directly \cite{Liu2023Matcher:Matching,
Zhang2024BridgeSemantically, CuttanoINSID3:DINOv3, Sun2026Training-freeMatching}.
What did not change is where the prediction comes from. In these methods it is
still routed, at some stage, through a similarity computed between the support
image and the query. Under domain shift that similarity is exactly the quantity
that has been corrupted, and the corruption is not uniform: two regions of the same
class can be embedded far apart when the class is visually heterogeneous, which is
the normal case in the domains CD-FSS is built from. The signal these methods
depend on most is the one the benchmark is constructed to break.

We propose \textbf{GRAFT} (\textbf{GRA}ph-propagated \textbf{F}ew-shot
\textbf{T}ransduction), which uses the fragile signal only to seed and the robust
one to decide. Support prototypes supply an initial dense score field over query
patches; a region class scoring stage sharpens it using both first-order alignment
to prototype directions and a second-order term that matches the covariance of a
class rather than any single direction; and a seeded label propagation stage then
diffuses that field across a graph whose edges are the query's \emph{own}
patch-to-patch affinities. Nothing is trained, on either domain, and no mask decoder
is attached. The propagation is where the method's novelty concentrates. It treats
the query image as a manifold to be regularised over rather than as a set of
independent pixels to be classified, so a patch whose support-derived score is
unreliable is pulled toward the consensus of the patches the backbone judges most
similar to it.

Recent training-free work has begun to exploit query structure too, but by
committing to it early: INSID3 \cite{CuttanoINSID3:DINOv3} partitions the query
into hard regions by agglomerative clustering before selecting among them, and RSRM
\cite{Sun2026Training-freeMatching} collapses query-side evidence into prototypes
before matching. Both discard the soft geometry before the class decision is made,
and a boundary placed incorrectly cannot be recovered afterwards. GRAFT makes no
such commitment: it keeps the full weighted graph and lets query geometry act as a
prior on the decision rather than a partition preceding it. The result is the
strongest training-free CD-FSS performance we are aware of, at $70.97$ (1-shot) and
$76.19$ (5-shot) mIoU averaged over four target domains, and the best 1-shot average
in our comparison including methods that retrain on the target.

\paragraph{Multi-class episodes.}
Few-shot segmentation is reported overwhelmingly as a binary problem, in which the
episode contains one foreground class and the segmenter has only to separate it from
everything else. Deployment rarely looks like that: an inspection or diagnostic system
is seldom asked to find one thing. Being training-free turns out to cost nothing here
and to buy a good deal. The label space is a property of the episode rather than of any
learned classifier head, so widening it from one class to twenty requires no
retraining, no reconfiguration and no change to the pipeline --- and because nothing is
fitted to the episode, there is nothing to overfit to its particular label set. GRAFT
accordingly degrades far more gracefully with the number of prompted classes than the
published $N$-way curves. We also report $N$-way results on the cross-domain benchmarks,
which to our knowledge have not been evaluated in this setting before, so that later
work has numbers to compare against.

\paragraph{Contributions.}
\begin{itemize}
\item We introduce GRAFT, a training-free framework for cross-domain few-shot
segmentation that seeds a dense score field from support prototypes and regularises
it by propagation over the query image's own patch affinity graph, deriving all
spatial refinement from structure internal to the query.

\item GRAFT attains the strongest reported training-free CD-FSS results, averaging
$70.97$ and $76.19$ mIoU at 1- and 5-shot, and the best 1-shot average overall, ahead
of every method in our comparison including those that retrain on the target domain.
Against backbone-controlled baselines the lead is attributable to the method rather
than to feature quality, and it is won by robustness: GRAFT is the only method in the
training-free cohort with no weak domain.

\item We evaluate GRAFT in the multi-class ($N$-way) setting, where it degrades far
more gracefully with the number of prompted classes than the published $N$-way curves
on COCO-20$^i$, and we report the first $N$-way results we are aware of on the
cross-domain targets.
\end{itemize}

\section{Related Work}

\textbf{Few-shot semantic segmentation.}
FSS segments a query image given a small support set of pixel-annotated
examples. The dominant formulation has been prototypical: PANet
\cite{Wang2020PANet:Alignment} learns a metric space through prototype
alignment regularisation, and PFENet \cite{Tian2022PriorSegmentation} adds a
training-free prior mask to reduce bias toward base classes. Later work
enriched the matching itself, through adaptive multi-prototype generation
\cite{Li2021AdaptiveSegmentation}, intermediate feature mining
\cite{Liu2022IntermediateSegmentation}, and dense support--query correlation
with transformers \cite{Shi2022DenseSegmentation,
Zhang2022Feature-ProxySegmentation, Yan2025CAMSNet:Block}, trading
computational cost for finer correspondence. What unites this line is the
episodic protocol: thousands of simulated tasks sampled from base classes.
The matching mechanisms it produces are tuned to source-domain textures and
geometries, which is precisely the assumption a cross-domain evaluation
removes.

\textbf{Training-free segmentation with frozen foundation models.}
Self-supervised backbones weakened the case for meta-training. Matcher
\cite{Liu2023Matcher:Matching} showed that dense matching over frozen DINOv2
\cite{Oquab2023DINOv2:Supervision} features rivals trained models with no
parameter updates, and PerSAM \cite{Zhang2023PersonalizeShot} derived prompts
from a single support embedding to drive the decoder of SAM
\cite{Kirillov2023SegmentAnything}. GF-SAM \cite{Zhang2024BridgeSemantically}
propagates point correspondences between support and query and aggregates the
resulting SAM masks. More recent work builds directly on DINOv3.
INSID3 \cite{CuttanoINSID3:DINOv3} performs in-context segmentation from a
single frozen backbone with no decoder or auxiliary model, debiasing the
positional component of the features and then decomposing the query into
coherent regions by agglomerative clustering, retaining those that match the
reference under backward correspondence. RSRM \cite{Sun2026Training-freeMatching}
observes that inserting a foundation model into a trainable CD-FSS pipeline
often yields marginal or negative returns, and instead aggregates query-side
information to narrow the support--query semantic gap before matching against
a bank of diverse prototypes.

Our own prior work is the immediate reference point. FSSDINO
\cite{Zakir2026SemanticSelectionGap} showed that a minimal classifier over frozen
DINOv3 --- class-specific prototypes with a second-order Gram refinement, and no
training of any kind --- is already competitive on binary, multi-class and
cross-domain benchmarks, and used it to diagnose a gap between last-layer and
optimal intermediate features. The prototype construction of
Section~\ref{sec:proto} and the region class scoring of Section~\ref{sec:scoring}
follow that classifier. What the present work adds is the transductive stage of
Section~\ref{sec:propagation} --- the query-side affinity graph, its seeding, and
the query-prototype re-estimation --- together with the multi-class measurement
analysis of Section~\ref{sec:disc:nway}. Table~\ref{tab:ablation_study} separates
the two: the classifier alone averages $67.1$ mIoU at 1-shot and the transductive
stage supplies the remaining $+3.9$, the largest single component contribution.

The last two are the closest antecedents of this work, and share its premise
that the query image carries usable structure of its own. They differ in how
that structure is committed to. INSID3 resolves the query into a hard
partition and then selects among regions; RSRM summarises it into prototypes.
Both discretise before the class decision is made, so a region assigned
incorrectly, or a boundary placed inside an object, cannot be recovered
downstream. GRAFT makes no such commitment: it retains the full patch-level
affinity structure as a weighted graph and diffuses a dense, support-derived
score field across it, so query geometry acts as a soft regulariser on the
class decision rather than as a partition preceding it. A second difference is
the decoder. Matcher and GF-SAM inherit a mask prior learned on natural
images, and Section~\ref{sec:disc:binary_cdfss} shows that prior does not
survive domain shift: GF-SAM leads on FSS-1000 and falls below a pre-DINOv3
baseline on Chest-X. GRAFT attaches no decoder and derives its refinement
entirely from the query's own feature field.

\textbf{Cross-domain FSS and test-time adaptation.}
CD-FSS evaluates transfer to targets whose visual statistics differ sharply
from the source, such as dermoscopic, radiographic and aerial imagery. PATNet
\cite{Lei2024Cross-DomainSegmentation} learns a transformation into a
domain-agnostic prototype space, and ABCDFSS \cite{Herzog2024AdaptSegmentation}
adapts to the target episode at inference. IFA \cite{Nie2024Cross-DomainMining}
mines support-to-query and query-to-support correspondences with an iterative
adaptor, and LoEC \cite{Liu2025TheSegmentation} likewise pairs source-side
pretraining with supervised target adaptation; DATO
\cite{Li2025Dual-AgentSegmentation} avoids target retraining but still trains
on the source. HERA \cite{Ma2026SelectiveSegmentation} keeps the backbone
frozen and updates only a small parameter fraction at test time, selecting the
most suitable layer per episode before entropy regularisation and pixel-wise
calibration. These methods differ in how much they optimise and where, but all
of them spend gradient steps to close the domain gap. GRAFT spends none, on
either side, and Section~\ref{sec:disc:binary_cdfss} shows it nonetheless
attains the best 1-shot average across this entire group.

\textbf{Transductive inference and label propagation.}
GRAFT's premise is that the unlabelled query is itself evidence, which places
it in the transductive tradition. RePRI \cite{Boudiaf2021RePRI} is the
canonical single-query transductive FSS baseline and introduced the
domain-shift protocol that CD-FSS inherits; it fits a linear classifier on the
query, regularised by a Kullback--Leibler (KL) term on the foreground proportion. The distinction
from GRAFT is mechanistic rather than incidental: RePRI optimises parameters
per query, whereas GRAFT fits nothing and instead diffuses a fixed score field
over the query's own affinity graph. The diffusion operator is the
local-and-global-consistency propagation of Zhou et al.
\cite{ZhouLearningConsistency}, $Y^{\star} = (1-\alpha)(I - \alpha S)^{-1} Y_0$
with $S = D^{-1/2} W D^{-1/2}$. We depart from their setting in one respect
that matters. Their $\alpha$ is calibrated for sparse seeding, where the field
must be carried far from a handful of labelled points; our seeding is dense,
since every query patch already carries a support-derived score, and at
$\alpha = 0.99$ the diffusion overwrites that prior rather than regularising
it, costing up to $9.8$ mIoU.

The graph itself follows Deep Spectral Methods
\cite{Melas-Kyriazi2022DeepLocalization}, which partitions a single image's
patch tokens through the Laplacian of their affinity matrix and remains the
strongest purely unsupervised intra-image prior. One construction detail
differs: they build affinity from the keys of the final attention layer,
arguing that keys are intended for self-aggregation of similar features,
whereas we use the output tokens. We evaluated both and measured a difference
of $0.06$ mIoU, within noise. A related way to exploit the query is to
summarise it: self-support FSS \cite{FanSelf-SupportSegmentation} pools the
query's own high-confidence pixels into a query-side prototype and mixes it
with the support prototype before re-scoring. That reduces the query to a
small number of vectors, whereas propagation preserves the patch-level
geometry that lets region boundaries survive the class decision. Finally, what
the graph contains depends on the backbone: Darcet et al.
\cite{DarcetVISIONREGISTERS} identify high-norm artifact tokens in
low-information regions of ViT feature maps, and although DINOv3 ships
registers that mitigate the effect, any claim about intra-image affinity
inherits the caveat.

\textbf{Multi-class few-shot segmentation.}
FSS is reported overwhelmingly as a binary problem, and CD-FSS benchmarks are
constructed accordingly. Where $N$-way results do appear they are in-domain:
LabelAnything \cite{DeMarinis2024LabelPrompts} reports a sweep over ways on
COCO-20$^i$ together with a sequential multi-class adaptation of the binary DCAMA
\cite{Shi2022DenseSegmentation}, and both curves fall steeply as ways are added. Those
are the two references we compare against in Section~\ref{sec:disc:nway}. We are not
aware of $N$-way results on the cross-domain targets, which is why the sweep we report
there carries no comparison.

\begin{figure}[htbp]
  \centering
   \includegraphics[width=1.0\linewidth]{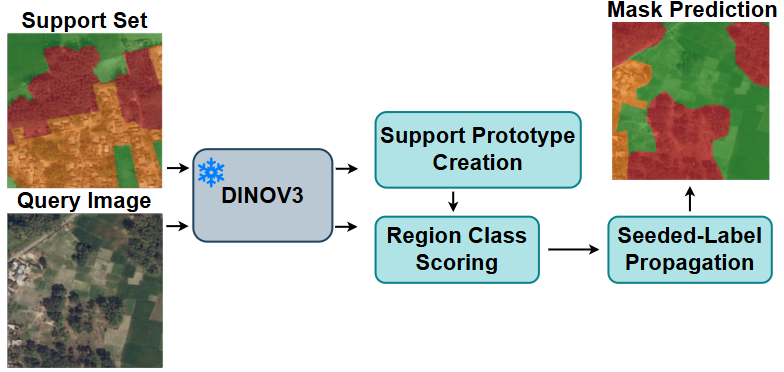}
   \caption{\textbf{The GRAFT pipeline.} The annotated support set and the unlabelled
   query are encoded once by a frozen DINOv3 backbone, which is never updated. Support tokens are then stratified by the downsampled
   support masks and summarised per class into a bank of $R$ spherical $k$-means
   centroids together with a second-moment matrix $G_c$
   (\emph{Support Prototype Creation}, Section~\ref{sec:proto}). Region class scoring
   compares every query token against both summaries and produces a dense score field
   over the query (Section~\ref{sec:scoring}). That field then seeds a diffusion over a
   $\kappa$-nearest-neighbour graph built on the query's own token affinities, which
   resolves the labelling; the diffused field re-estimates one query-side prototype per
   class, and scoring and diffusion are re-run once
   (\emph{Seeded-Label Propagation}, Section~\ref{sec:propagation}).}
   \label{fig:graft}
\end{figure}

\section{Method}
\label{sec:method}

The proposed framework, \textbf{GRAFT} (\textbf{GRA}ph-propagated \textbf{F}ew-shot
\textbf{T}ransduction), is a training-free inference scheme for cross-domain few-shot
semantic segmentation. It operates without updating any parameters and without
test-time fine-tuning. Its shape follows from a specific reading of what domain shift
does to a frozen feature field, which Section~\ref{sec:motivation} establishes before
any component is introduced; the three stages that follow --- prototype construction
(Section~\ref{sec:proto}), region class scoring (Section~\ref{sec:scoring}) and
seeded label propagation (Section~\ref{sec:propagation}) --- are each a consequence of
it. Figure~\ref{fig:graft} shows the three stages and the single point at which the
pipeline crosses the image boundary.

\subsection{Inter-Image versus Intra-Image Correspondence}
\label{sec:motivation}

\begin{figure}[htbp]
  \centering
  \includegraphics[width=1.0\linewidth]{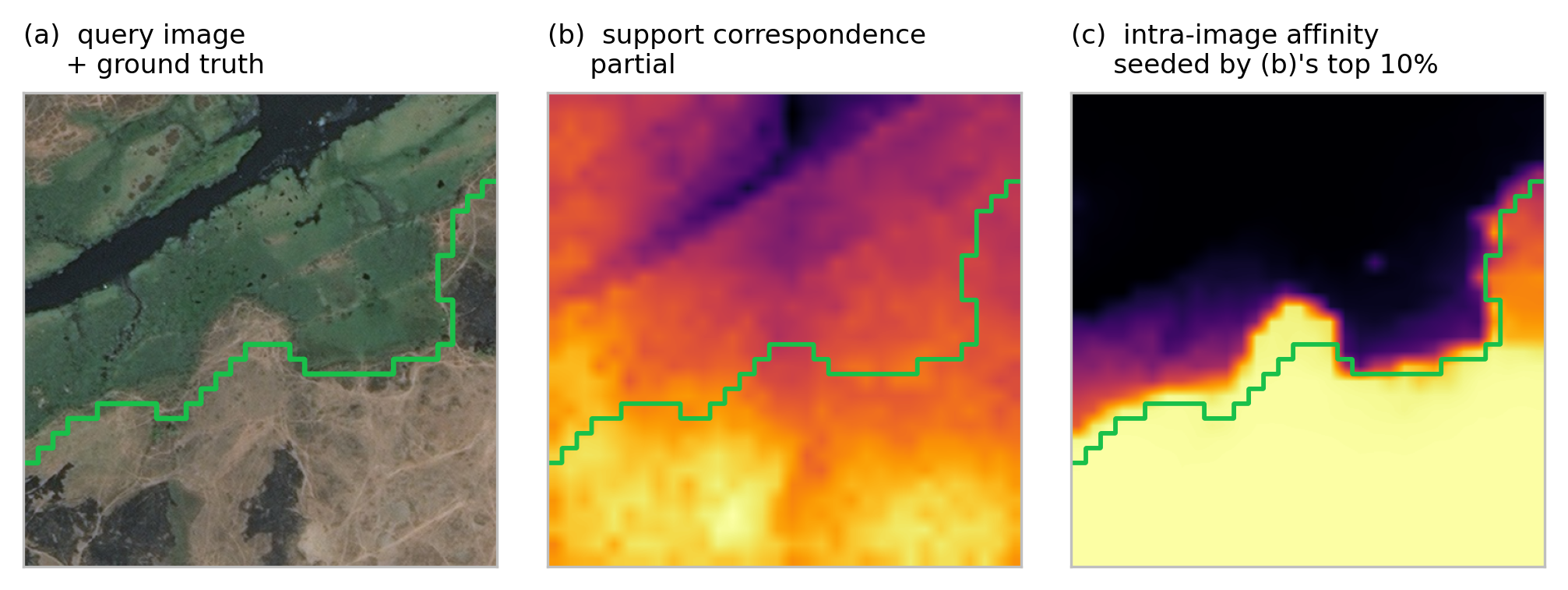}
  \caption{\textbf{The two signals a frozen backbone offers, on one episode.}
  \textbf{(a)} The query image with the target class outlined in green.
  \textbf{(b)} For every query token, its best cosine match to any support prototype
  of that class. The response is diffuse: part of the class answers, part does not,
  and background answers wherever it happens to resemble the support's appearance.
  The class boundary is barely legible in it. \textbf{(c)} Anchoring only the most
  and least support-like $10\%$ of tokens from (b) and diffusing over the query's own
  $\kappa$-nearest-neighbour affinity graph --- the operator of
  Section~\ref{sec:propagation}, using no information from outside the query ---
  recovers a field that follows the ground-truth contour. Reading both maps at the
  same operating point, by taking their top-$\lvert \mathrm{GT} \rvert$ tokens, the
  illustrated episode moves from $68.0$ to $84.5$ IoU. Over $200$ episodes the
  mean movement is $+2.1$ IoU: the operator sharpens an estimate that is already
  partly right and amplifies one that is not, which is the seed dependence analysed
  in Section~\ref{sec:disc:ablation}. The panel illustrates the mechanism; it is not a
  claim of uniform improvement.
  \textbf{Aggregates behind the two claims in the text.} Holding the prototype family,
  the decision rule and the class fixed, prototypes fitted on one half of a support
  image classify the unseen half of that \emph{same} image at $99.0\%$ but a
  \emph{different} image of the same class at $45.0\%$ (ISIC; $79.3\%$ against
  $51.6\%$ on DeepGlobe, $500$ episodes). A query token's $20$ nearest neighbours
  share its label $95.7\%$ of the time when drawn from the query's own tokens against
  $64.0\%$ when drawn from the support's (DeepGlobe; $91.0\%$ against $63.7\%$ on
  ISIC, $200$ episodes). Both are patch-level accuracies under a nearest-prototype
  rule, not mIoU, and are not comparable with Table~\ref{tab:cross_domain_fss}.}
  \label{fig:motivation}
\end{figure}

Two measurements shape the design that follows. Both use a deliberately simple
decision rule rather than the read-out of Section~\ref{sec:scoring}, so that they
characterise the feature space rather than the method.

\paragraph{Inter-image correspondence is partial.}
Prototypes built from a support image do match query tokens of their class --- but
only some of them. Holding the prototype family, the decision rule and the class
fixed, and changing only which \emph{image} the test tokens are drawn from, accuracy
collapses at the image boundary rather than at the class boundary (caption,
Figure~\ref{fig:motivation}); panel (b) shows what that leaves behind on one query. The prototype encodes image identity alongside class
identity, so the tokens it recovers are those that happen to resemble the support's
particular appearance, not the class as it appears in this query. This is the signal
every support-matching method routes its prediction through, and it is the signal
domain shift degrades.

\paragraph{Intra-image correspondence is not.}
The same features, compared \emph{within} one image, remain strongly class-coherent:
a query token's nearest neighbours among the query's own tokens overwhelmingly share
its label, far more often than its nearest neighbours among the support's tokens do
(caption, Figure~\ref{fig:motivation}). A token whose support-derived score is
unreliable is therefore surrounded by tokens that collectively are not, and that
local structure is available without ever crossing the image boundary.

Together these say where each signal should be used. The support is the only source
of class identity in an episode and cannot be dispensed with, but it should be asked
only for an initial, partial estimate. The query's own affinity structure is the more
reliable quantity and should decide the final labelling. Sections~\ref{sec:proto}
to~\ref{sec:propagation} implement exactly that division: prototypes and region class
scoring produce the estimate, and seeded label propagation over the query's own graph
resolves it.

\subsection{Problem Setting and Notation}
\label{sec:setting}

An $N$-way $k$-shot episode comprises a support set
\begin{equation}
    \mathcal{S} = \bigl\{ (I^s_j,\, M^s_j) \bigr\}_{j=1}^{Nk},
    \qquad I^s_j \in \mathbb{R}^{3 \times H \times W},
    \qquad M^s_j \in \{0,1\}^{K \times H \times W},
    \label{eq:episode}
\end{equation}
paired with a single unlabelled query image $I^q \in \mathbb{R}^{3 \times H \times W}$. Here $H \times W$ is the native spatial resolution and the support masks are one-hot along the class axis, $\sum_{c} M^s_{j,c}(\omega) = 1$ for every pixel $\omega$. Including the background as an explicit class gives a label space of $K = N + 1$ entries,
\begin{equation}
    \mathcal{C} = \{0, 1, \dots, K-1\},
    \label{eq:labelspace}
\end{equation}
where $c = 0$ denotes background. The standard cross-domain benchmarks are instantiated at $N = 1$, for which $K = 2$.

\paragraph{Notation.}
Calligraphic symbols denote sets ($\mathcal{S}$, $\mathcal{C}$, $\mathcal{F}_c$), italic capitals denote matrices ($X$, $P_c$, $W$), and lowercase symbols denote vectors and scalars. For a matrix $A$, the row indexed by $i$ is written $[A]_i$ and the scalar entry $A_{ic}$. Unit-normalisation of a vector is written $\hat{v} = v / \lVert v \rVert_2$, and $\epsilon > 0$ is a small constant guarding against division by zero.

\paragraph{Feature extraction.}
All images are processed by a frozen self-supervised vision transformer $f_\theta(\cdot)$ (e.g.\ DINOv3 ViT-B/16 with patch size $p$). For an image $I$, the encoder emits a grid of $h \times w$ spatial patch tokens of dimension $d$, with $h = \lfloor H/p \rfloor$ and $w = \lfloor W/p \rfloor$. Throughout, this grid is used in its flattened matrix form
\begin{equation}
    X = f_\theta(I) \in \mathbb{R}^{n \times d},
    \qquad n = h w,
    \label{eq:tokens}
\end{equation}
whose $i$-th row $x_i \in \mathbb{R}^{d}$ is the token at the $i$-th grid location under row-major ordering. We write $X^q$ for the query tokens and $X^s_j$ for the tokens of the $j$-th support image, whose $i$-th token is $x^s_{j,i}$. The pipeline comprises three sequential stages: support prototype construction (Sec.~\ref{sec:proto}), region class scoring (Sec.~\ref{sec:scoring}), and seeded label propagation (Sec.~\ref{sec:propagation}).

\subsection{Support Prototype Construction}
\label{sec:proto}

The support is the only source of class identity in an episode, so the first stage
extracts as much of it as the support can be trusted to give: a compact, multi-modal
summary of each class rather than a single vector. Dense support masks are transferred to the token grid by nearest-neighbour downsampling, which preserves binary indicator integrity:
\begin{equation}
    \tilde{M}^s_j = \operatorname{Down}_{h \times w}\bigl( M^s_j \bigr) \in \{0,1\}^{K \times h \times w},
    \label{eq:downsample}
\end{equation}
with each class channel $\tilde{M}^s_{j,c}$ flattened to $\{0,1\}^{n}$ to match the token ordering of \eqref{eq:tokens}. Support tokens are then stratified by class into the feature set
\begin{equation}
    \mathcal{F}_c = \Bigl\{\, x^s_{j,i} \in \mathbb{R}^{d} \;\Big\vert\; \bigl[\tilde{M}^s_{j,c}\bigr]_i = 1, \; 1 \le j \le Nk, \; 1 \le i \le n \,\Bigr\},
    \qquad c \in \mathcal{C},
    \label{eq:featset}
\end{equation}
and stacked row-wise into the matrix $F_c \in \mathbb{R}^{N_c \times d}$, where $N_c = \lvert \mathcal{F}_c \rvert$ is the number of support tokens carrying label $c$.

\paragraph{Multi-prototype summarisation.}
To accommodate intra-class multi-modality and feature distribution shift across domains, spherical $k$-means clustering is applied to $F_c$ under the cosine distance $d_{\cos}(a,b) = 1 - \langle \hat{a},\, \hat{b} \rangle$. The resulting unit-norm centroids form the prototype bank
\begin{equation}
    P_c = \bigl[\, \mu_{c,1};\, \mu_{c,2};\, \dots;\, \mu_{c,R_c} \,\bigr] \in \mathbb{R}^{R_c \times d},
    \qquad \lVert \mu_{c,r} \rVert_2 = 1,
    \label{eq:proto}
\end{equation}
where $R_c = \min(R, N_c)$ and $R$ is the target number of prototypes per class. The background $c = 0$ is treated as an explicit semantic class with its own bank $P_0 \in \mathbb{R}^{R_0 \times d}$, so that heterogeneous background clutter is modelled directly rather than left as an unmodelled residual.

\paragraph{Class-conditional second moment.}
In addition to the centroids, each class is summarised by the second-moment (Gram) matrix of its unit-normalised support tokens,
\begin{equation}
    G_c = \frac{1}{N_c} \sum_{x \in \mathcal{F}_c} \hat{x}\,\hat{x}^{\!\top} \in \mathbb{R}^{d \times d},
    \label{eq:gram}
\end{equation}
which is symmetric positive semi-definite with $\operatorname{tr}(G_c) = 1$, hence $\lambda_{\max}(G_c) \le 1$. This matrix captures feature co-activation structure that linear prototype similarity alone does not express.

\subsection{Region Class Scoring}
\label{sec:scoring}

With the class summaries fixed, the second stage turns them into the partial estimate
of Section~\ref{sec:motivation}: a dense score field over the query. It measures the
alignment between the query tokens $X^q \in \mathbb{R}^{n \times d}$ and each class
summary $(P_c, G_c)$, producing a class score field $Z$ over the image. The
per-prototype and second-order maps of \eqref{eq:cos} and \eqref{eq:quad} are computed
on the token grid; the aggregation that follows is not.

\paragraph{First-order cosine maps.}
Each prototype $\mu_{c,r}$ induces a similarity map $u_{c,r} \in [-1,1]^{n}$ over the query tokens,
\begin{equation}
    \bigl[ u_{c,r} \bigr]_i = \langle \mu_{c,r},\, \hat{x}^q_i \rangle,
    \qquad 1 \le i \le n, \quad 1 \le r \le R_c.
    \label{eq:cos}
\end{equation}

\paragraph{Second-order (Gram) map.}
Each query token is additionally scored by the quadratic form of the class's second moment,
\begin{equation}
    \bigl[ g_c \bigr]_i = \bigl( x^q_i \bigr)^{\!\top} G_c \, x^q_i \;\ge\; 0,
    \label{eq:quad}
\end{equation}
non-negative because $G_c$ is positive semi-definite. Expanding \eqref{eq:gram} gives an equivalent reading,
\begin{equation}
    \bigl[ g_c \bigr]_i = \frac{1}{N_c} \sum_{x \in \mathcal{F}_c} \bigl\langle x^q_i,\, \hat{x} \bigr\rangle^{2},
    \label{eq:quad_expand}
\end{equation}
the mean squared alignment of the query token with the class's support tokens. It is large wherever the token lies in the subspace those tokens occupy, irrespective of sign and of which prototype the token most resembles. This is information the first-order maps cannot express, since \eqref{eq:cos} compares a token only to a class mean direction: a token matching no single prototype well, but lying within the class's spread, scores low there and high here. The form is taken on the raw token, so its magnitude carries the token norm as well as its direction; the min--max rescale that follows removes that scale and places the channel on the same footing as \eqref{eq:cos}:
\begin{equation}
    \bigl[ \bar{g}_c \bigr]_i = \frac{\bigl[ g_c \bigr]_i - \min_{\ell} \bigl[ g_c \bigr]_\ell}{\max_{\ell} \bigl[ g_c \bigr]_\ell - \min_{\ell} \bigl[ g_c \bigr]_\ell + \epsilon} \in [0,1].
    \label{eq:minmax}
\end{equation}

\paragraph{Channel set.}
For each class, the first-order maps and the second-order map are collected into a channel set of cardinality $R_c + 1$:
\begin{equation}
    \mathcal{A}_c = \bigl\{ u_{c,1},\, u_{c,2},\, \dots,\, u_{c,R_c} \bigr\} \cup \bigl\{ \bar{g}_c \bigr\}.
    \label{eq:channels}
\end{equation}

\paragraph{Upsampling precedes aggregation.}
Each channel is first bilinearly upsampled from the $h \times w$ token grid to the image resolution, and the aggregation is applied at that resolution:
\begin{equation}
    a^{\uparrow} = \operatorname{Up}_{H \times W}(a), \quad a \in \mathcal{A}_c,
    \qquad
    Z_c(\omega) = \Phi\Bigl( \bigl\{ a^{\uparrow}(\omega) \bigr\}_{a \in \mathcal{A}_c} \Bigr),
    \qquad Z \in \mathbb{R}^{K \times H \times W}.
    \label{eq:upagg}
\end{equation}
The ordering is a deliberate accuracy-for-compute trade. Aggregating on the token grid and upsampling the single resulting map would lock every decision boundary to the $p$-pixel grid, since the argmax would then be taken between values piecewise constant over a patch. Upsampling each channel first lets the argmax place a boundary \emph{inside} a patch, at the cost of $\lvert \mathcal{A}_c \rvert$ interpolations instead of one. At $512 \times 512$ this is the larger of the two effects and we adopt it throughout.

\paragraph{Shifted max--mean aggregation.}
The aggregation $\Phi$ shifts channels to non-negative values by $a \mapsto a + 1$ and takes the product of their maximum and mean responses:
\begin{equation}
    \Phi\bigl(\{a\}\bigr) = \left( \max_{a \in \mathcal{A}_c} \bigl[ a + 1 \bigr] \right) \cdot \left( \operatorname*{mean}_{a \in \mathcal{A}_c} \bigl[ a + 1 \bigr] \right) \;\ge\; 0.
    \label{eq:score}
\end{equation}
The maximum term rewards the single best-matching mode of a multi-modal class, while the mean term rewards broad agreement across modes. The shift is what makes the product well behaved: on raw cosines in $[-1,1]$ the product is not monotone in similarity, since a class whose channels are uniformly negative yields a positive product and can outrank a class with a genuine but weak positive response. Adding a constant makes both factors non-negative and removes the inversion. The constant is fixed rather than a data-dependent $a - \min a$, which would grant a larger offset to whichever class happened to contain the most negative outlier, ranking classes by the shape of their tail rather than by how well they match. The cosine channels of \eqref{eq:cos} are thereby mapped into $[0,2]$, whereas the already non-negative $\bar{g}_c$ occupies $[1,2]$.

One property of \eqref{eq:minmax} should be stated explicitly, because the field it
feeds is reduced by an argmax \emph{across} classes. The rescale is computed per class,
so each class's second-order channel is stretched onto $[0,1]$ independently: it encodes
where within a class's own response a token ranks, and carries no information about how
strongly that class responds relative to another. A class whose Gram response is
uniformly weak therefore reaches the aggregator on the same footing as one whose
response is strong, and the second-order term can in principle move the cross-class
ranking on that basis alone. We retain the per-class form because the first-order
channels of \eqref{eq:cos} are left unnormalised and do carry cross-class magnitude, so
the product in \eqref{eq:score} is not blind to it, and because the second-order term
refines a decision the cosine channels dominate. The limitation is nonetheless real, and
a scale shared across classes is the natural alternative to test.

\subsection{Seeded Label Propagation}
\label{sec:propagation}

Everything to this point has depended on correspondence across the image boundary, and
Section~\ref{sec:motivation} is the reason we stop there. The final stage hands the
decision to the signal that does not cross that boundary: the score field is diffused
over a self-affinity graph built on the query's own tokens, so that labelling decisions
are made jointly over the image rather than independently per token.

\paragraph{Soft seed construction.}
The score field is resampled to the token grid, the resolution at which the graph is defined, and written $Z \in \mathbb{R}^{n \times K}$. It is converted into an initial probability field $Y^{(0)} \in \mathbb{R}^{n \times K}$ by globally standardised softmax scaling,
\begin{equation}
    Y^{(0)}_{ic} = \operatorname{softmax}_{c} \left( \beta \cdot \frac{Z_{ic} - \bar{z}}{s_z} \right)
    = \frac{\exp\!\bigl( \beta ( Z_{ic} - \bar{z} ) / s_z \bigr)}{\sum_{c' \in \mathcal{C}} \exp\!\bigl( \beta ( Z_{ic'} - \bar{z} ) / s_z \bigr)},
    \label{eq:seed}
\end{equation}
where $\bar{z}$ and $s_z$ are the scalar mean and standard deviation of all $nK$ entries of $Z$, and $\beta > 0$ is an inverse-temperature parameter. Because the softmax is invariant to a constant shift of its arguments, the centring by $\bar{z}$ cancels within each row; standardisation therefore acts purely as an episode-adaptive temperature $\beta / s_z$, which is precisely its purpose under cross-domain score-scale drift.

\paragraph{Query graph construction.}
Pairwise squared Euclidean distances between unit-normalised query tokens reduce to cosine dissimilarities,
\begin{equation}
    \Delta_{ij} = \lVert \hat{x}^q_i - \hat{x}^q_j \rVert_2^2 = 2 \bigl( 1 - \langle \hat{x}^q_i,\, \hat{x}^q_j \rangle \bigr) \in [0,4].
    \label{eq:dist}
\end{equation}
A Gaussian kernel with a self-tuning bandwidth $\sigma_f$ defines the dense affinities
\begin{equation}
    W^{\text{full}}_{ij} = \exp\!\left( -\frac{\Delta_{ij}}{2 \sigma_f^2} \right) \mathbf{1}\!\left[i \neq j\right],
    \qquad
    \sigma_f = \frac{1}{n} \sum_{i=1}^{n} \sqrt{\Delta_{i,(\kappa)}},
    \label{eq:kernel}
\end{equation}
where $\Delta_{i,(\kappa)}$ is the squared distance from token $i$ to its $\kappa$-th nearest neighbour, so that $\sigma_f$ adapts to the local density of the query feature cloud. Edges are restricted to the $\kappa$-nearest-neighbour sets and the result is symmetrised by union: an edge survives, at its full kernel weight, if \emph{either} endpoint ranks the other among its $\kappa$ nearest,
\begin{equation}
    B_{ij} = \mathbf{1}\!\left[j \in \mathcal{N}_\kappa(i)\right] \;\vee\; \mathbf{1}\!\left[i \in \mathcal{N}_\kappa(j)\right],
    \qquad
    W = W^{\text{full}} \odot B \in \mathbb{R}^{n \times n}.
    \label{eq:sparsify}
\end{equation}
$W$ is symmetric by construction. Sparsification matters in its own right: dense propagation lets every node receive mass from every other, which is the leakage-to-distractors failure the operator exists to suppress.

\paragraph{Graph diffusion.}
With degree matrix $D = \operatorname{diag}(W \mathbf{1}_n)$ and symmetrically normalised affinity $S = D^{-1/2} W D^{-1/2}$, the class score field is propagated for $T$ iterations following the local-and-global consistency scheme:
\begin{equation}
    Y^{(t+1)} = \alpha S Y^{(t)} + (1 - \alpha) Y^{(0)},
    \qquad t = 0, \dots, T-1,
    \label{eq:lgc}
\end{equation}
with $\alpha \in (0,1)$ trading graph smoothness against seed retention. Since the eigenvalues of $S$ lie in $[-1,1]$, the iteration is a contraction and converges to the closed-form solution
\begin{equation}
    Y^{\star} = (1 - \alpha) \bigl( I_n - \alpha S \bigr)^{-1} Y^{(0)},
    \label{eq:closed}
\end{equation}
which \eqref{eq:lgc} approximates at a cost linear in the number of graph edges. We denote the propagated field after $T$ iterations by $Y \in \mathbb{R}^{n \times K}$.

\paragraph{Query prototype re-estimation and second pass.}
The diffused field supplies refined, spatially coherent class confidences on the query side. Let
\begin{equation}
    \mathcal{O}_c = \Bigl\{ i \;\Big\vert\; \operatorname*{arg\,max}_{c' \in \mathcal{C}} Y_{ic'} = c \Bigr\},
    \label{eq:assign}
\end{equation}
and let $\mathcal{H}_c \subseteq \mathcal{O}_c$ collect the tokens whose confidence $Y_{ic}$ falls in the top $\tau$ quantile of $\{ Y_{ic} \}_{i \in \mathcal{O}_c}$. These high-confidence tokens are pooled into a single unit-norm query prototype,
\begin{equation}
    q_c = \frac{\sum_{i \in \mathcal{H}_c} Y_{ic} \, x^q_i}{\sum_{i \in \mathcal{H}_c} Y_{ic} + \epsilon},
    \qquad
    \hat{q}_c = q_c / \lVert q_c \rVert_2,
    \label{eq:qproto}
\end{equation}
the normalisation ensuring commensurability with the unit-norm centroids of \eqref{eq:proto}. The bank is augmented by concatenation,
\begin{equation}
    P'_c = \bigl[\, P_c \,;\, \hat{q}_c \,\bigr] \in \mathbb{R}^{(R_c + 1) \times d},
    \label{eq:bank}
\end{equation}
and scoring \eqref{eq:score} and diffusion \eqref{eq:lgc} are re-executed with $P'_c$ to yield the refined field $Y' \in \mathbb{R}^{n \times K}$. The graph $W$ depends only on $X^q$ and is therefore reused without recomputation. If $\mathcal{H}_c = \emptyset$ for some class, that bank is left unaugmented, $P'_c = P_c$.

\paragraph{Dense upsampling and final inference.}
The refined token-level field $Y'$ is reshaped to the grid $h \times w$, bilinearly upsampled to the native resolution, and reduced by a channel-wise argmax to the pixel-level prediction $\hat{y} \in \mathcal{C}^{H \times W}$:
\begin{equation}
    \hat{y}(\omega) = \operatorname*{arg\,max}_{c \in \mathcal{C}} \; \bigl[ \operatorname{Up}_{H \times W} ( Y' ) \bigr]_c (\omega),
    \qquad \omega \in \{1,\dots,H\} \times \{1,\dots,W\}.
    \label{eq:final}
\end{equation}

\subsection{Configuration}
\label{sec:method:config}

Table~\ref{tab:hparams} lists every value the method uses, and Algorithm~\ref{alg:graft} gives the corresponding inference procedure for a single episode. One configuration serves
all five benchmarks, with a single exception in the aggregation operator that
Section~\ref{sec:disc:ablation} isolates and explains. The only stochastic component
is the initialisation of $k$-means, which is seeded per episode from the episode
index so that each episode is independently reproducible.

\begin{table}[htbp]
\centering
\caption{Complete configuration. One setting is used for every benchmark; the
Chest-X aggregation is the only per-benchmark choice.}
\label{tab:hparams}
\begin{threeparttable}
\begin{tabular}{llc}
\toprule
\textbf{Stage} & \textbf{Parameter} & \textbf{Value} \\
\midrule
Encoder & backbone $f_\theta$ & DINOv3 ViT-B/16, frozen \\
        & input resolution $H \times W$ & $512 \times 512$ \\
\midrule
Prototypes & per class $R$ (background incl.) & $3$ \\
           & clustering & spherical $k$-means \\
\midrule
Scoring & aggregation $\Phi$ & shifted $\max \times \operatorname{mean}$\tnote{*} \\
        & second-order channel & enabled \\
\midrule
Seed & inverse temperature $\beta$ & $2.0$ \\
\midrule
Graph & neighbours $\kappa$ & $20$ \\
      & bandwidth $\sigma_f$ & self-tuning, Eq.~\eqref{eq:kernel} \\
      & spatial kernel & none \\
\midrule
Diffusion & $\alpha$ & $0.9$ \\
          & iterations $T$ & $50$ \\
\midrule
Re-estimation & passes & $2$ \\
              & quantile $\tau$ & $0.1$ \\
              & bank update & concatenation, Eq.~\eqref{eq:bank} \\
\bottomrule
\end{tabular}
\begin{tablenotes}\footnotesize
\item[*] $\max$ alone on Chest-X; see Section~\ref{sec:disc:ablation}.
\end{tablenotes}
\end{threeparttable}
\end{table}

\begin{algorithm}[t]
\caption{GRAFT inference for a single episode}
\label{alg:graft}
\begin{algorithmic}[1]
\Require Support set $\mathcal{S} = \{(I^s_j, M^s_j)\}_{j=1}^{Nk}$, query image $I^q$, frozen encoder $f_\theta$
\Require Prototypes per class $R$, inverse temperature $\beta$, neighbours $\kappa$, diffusion weight $\alpha$, iterations $T$, quantile $\tau$
\Ensure Segmentation mask $\hat{y} \in \mathcal{C}^{H \times W}$
\State $X^q \gets f_\theta(I^q)$; \; $X^s_j \gets f_\theta(I^s_j)$, $j = 1,\dots,Nk$ \Comment{tokens in $\mathbb{R}^{n \times d}$}
\State $\tilde{M}^s_j \gets \operatorname{Down}_{h \times w}(M^s_j)$ \Comment{nearest-neighbour, Eq.~\eqref{eq:downsample}}
\For{each class $c \in \mathcal{C}$}
    \State $F_c \gets \textsc{GatherTokens}(\{X^s_j\}, \{\tilde{M}^s_j\}, c)$ \Comment{$F_c \in \mathbb{R}^{N_c \times d}$, Eq.~\eqref{eq:featset}}
    \State $P_c \gets \textsc{SphericalKMeans}(F_c, R_c)$ \Comment{$P_c \in \mathbb{R}^{R_c \times d}$, $R_c = \min(R, N_c)$}
    \State $G_c \gets \frac{1}{N_c} \sum_{x \in \mathcal{F}_c} \hat{x} \hat{x}^{\!\top}$ \Comment{$G_c \in \mathbb{R}^{d \times d}$, Eq.~\eqref{eq:gram}}
\EndFor
\State $Z \gets \textsc{RegionClassScoring}(X^q, \{P_c\}, \{G_c\})$ \Comment{$Z \in \mathbb{R}^{K \times H \times W}$, Eqs.~\eqref{eq:upagg},~\eqref{eq:score}}
\State $Y^{(0)} \gets \textsc{StandardisedSoftmax}(Z, \beta)$ \Comment{$Y^{(0)} \in \mathbb{R}^{n \times K}$, Eq.~\eqref{eq:seed}}
\State $W \gets \textsc{BuildQueryGraph}(X^q, \kappa)$ \Comment{$W \in \mathbb{R}^{n \times n}$, Eq.~\eqref{eq:sparsify}}
\State $S \gets D^{-1/2} W D^{-1/2}$ \Comment{$D = \operatorname{diag}(W \mathbf{1}_n)$}
\State $Y \gets \textsc{Propagate}(S, Y^{(0)}, \alpha, T)$ \Comment{Eq.~\eqref{eq:lgc}}
\For{each class $c \in \mathcal{C}$}
    \State $\hat{q}_c \gets \textsc{ReestimateQueryPrototype}(X^q, Y, c, \tau)$ \Comment{Eq.~\eqref{eq:qproto}}
    \State $P'_c \gets [\, P_c \,;\, \hat{q}_c \,]$ \Comment{$P'_c \in \mathbb{R}^{(R_c + 1) \times d}$}
\EndFor
\State $Z' \gets \textsc{RegionClassScoring}(X^q, \{P'_c\}, \{G_c\})$
\State $Y^{\prime(0)} \gets \textsc{StandardisedSoftmax}(Z', \beta)$
\State $Y' \gets \textsc{Propagate}(S, Y^{\prime(0)}, \alpha, T)$ \Comment{$S$ reused; depends only on $X^q$}
\State $\hat{y} \gets \operatorname*{arg\,max}_{c} \operatorname{Up}_{H \times W}(Y')$ \Comment{Eq.~\eqref{eq:final}}
\end{algorithmic}
\end{algorithm}

\section{Experimental Setup}
\label{sec:exp}

\paragraph{Task.}
Each episode supplies a support set of $Nk$ annotated images --- $N$ classes with $k$
annotated examples each, so $N$ is the number of \emph{ways} and $k$ the number of
\emph{shots} --- together with one unlabelled query image, for which the method outputs
a dense label map. All predictions are evaluated at the image's native resolution.

\paragraph{Benchmarks.}
We evaluate on the four CD-FSS target domains established by PATNet
\cite{Lei2024Cross-DomainSegmentation} together with COCO-20$^i$.
\textbf{ISIC} \cite{Codella2019SkinISIC} is dermoscopic skin-lesion imagery with three
lesion classes; \textbf{Chest-X} \cite{Candemir2014LungRegistration} is grayscale chest
radiographs with lung-field masks, a single foreground class; \textbf{DeepGlobe}
\cite{Demir2018DeepGlobeImages} is aerial land cover with six classes;
\textbf{FSS-1000} \cite{Li2020FSS-1000:Segmentation} is $1000$ everyday object
categories, of which we use the official $240$-class test split; and
\textbf{COCO-20$^i$} \cite{Shaban2017One-ShotSegmentation} partitions $80$ COCO
categories into four disjoint folds of $20$. COCO-20$^i$ serves as the in-domain
reference and as the multi-class benchmark, being the only one of the five with enough
classes to sweep the way count far.

Episodes are drawn at a fixed seed, identical across every configuration we evaluate
ourselves --- GRAFT, every ablation, and the rows of
Table~\ref{tab:cross_domain_fss} we reproduced ourselves: $600$ for ISIC, Chest-X
and DeepGlobe, $2400$ for FSS-1000, and $1000$ per fold for COCO-20$^i$, whose results
are the mean over the four folds. The remaining rows of
Table~\ref{tab:cross_domain_fss} are values reported by their own authors, or by RSRM
in the case of Matcher and GF-SAM, obtained under those papers' episode samplers;
comparison across those groups is therefore between published protocols rather than
under a shared one.

\paragraph{Configuration selection.}
Every value in Table~\ref{tab:hparams} was fixed once, on COCO-20$^i$ fold~0, and
transferred unchanged to the four target domains; no target-domain annotation was
consulted in selecting any of them. Section~\ref{sec:disc:sens} reports how much the
result moves under each. Those figures come from a sweep run after the configuration
was frozen and are reported for transparency; they played no part in the selection.

\paragraph{Metrics.}
We report mean intersection-over-union computed from a confusion matrix pooled over all
episodes and macro-averaged over foreground classes, which is the convention the
published CD-FSS baselines use. Foreground--background IoU (FB-IoU) is the other
conventional binary measure; we do not use it in the cross-domain comparison, and
return to it only in Section~\ref{sec:disc:nway}, where its absence at $N > 1$ is part
of the point.

\paragraph{Multi-class protocol.}
An $N$-way episode draws the query class first and the $N-1$ competing classes
afterwards, each with its own supports. The query image belongs to the query class, so
exactly one prompted class is guaranteed present and the remainder are distractors that
may or may not appear. Each episode is sampled at the maximum way and smaller ways
are obtained by restriction, so that the curve is paired: episode $i$ is the same query
image and the same query class at every way. We sweep ways $\{1,\dots,6\}$ on
DeepGlobe, $\{1,2,3\}$ on ISIC --- the maxima their class counts permit --- and
$\{1,2,3,4,5,10,15,20\}$ on COCO-20$^i$. Intersection and union are accumulated per
semantic class across episodes, a class contributing only to episodes in which it was
active, and the mean is taken over classes active at least once.

\section{Results and Discussion}
\label{sec:results}

\begin{figure}[htbp]
  \centering
  \includegraphics[width=0.86\linewidth]{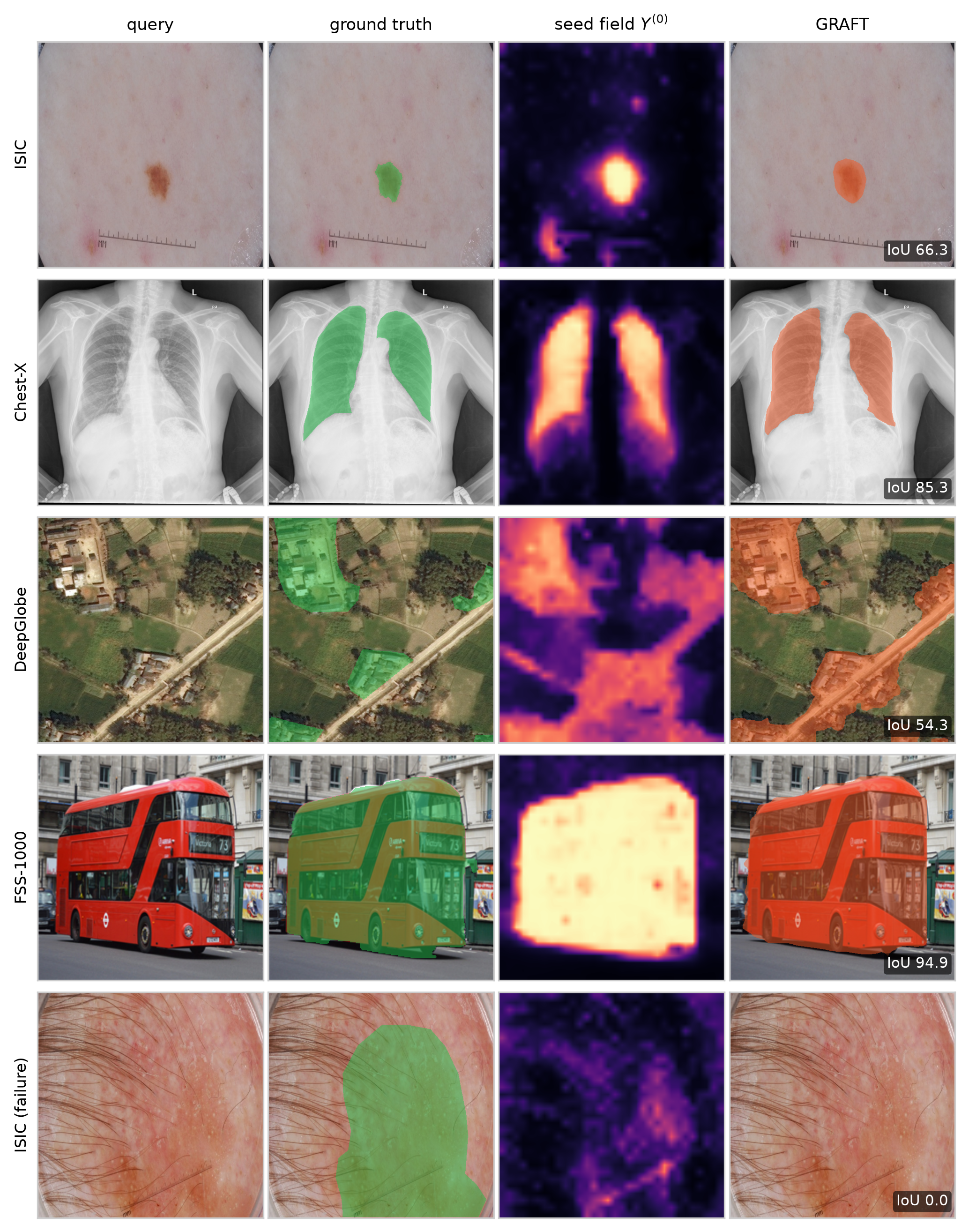}
  \caption{\textbf{Qualitative results on the four target domains, plus a failure
  case.} Each row is the \emph{median} episode of $40$ by GRAFT IoU, so the grid is
  representative rather than selected. The third column is the seed field $Y^{(0)}$ ---
  the support-derived estimate of Eq.~\eqref{eq:seed}, before any propagation --- and it
  is the point of the figure: the fragile signal supplies a diffuse, often partial
  estimate, and the labelling is resolved by diffusion over the query's own affinity
  graph. The last row shows the dominant failure mode: on a low-contrast ISIC lesion the
  seed never locates the target, and because propagation amplifies its seed it cannot
  recover one that has failed (Section~\ref{sec:disc:ablation}).}
  \label{fig:qualitative}
\end{figure}

\subsection{Binary Cross-Domain Few-Shot Segmentation}
\label{sec:disc:binary_cdfss}

Figure~\ref{fig:qualitative} shows the method's output on a median episode of each
target domain together with a failure case, and separates the two signals the method
uses: the seed column is what the support supplies, and the final column is what the
query's own affinity structure makes of it.

% ---------------------------------------------------------------------
\begin{table}[htbp]
\centering
\caption{Cross-domain few-shot segmentation comparison (mIoU). Best per column
in bold, second best underlined.}
\label{tab:cross_domain_fss}
\resizebox{\textwidth}{!}{
\begin{threeparttable}
\begin{tabular}{l cccccccccc}
\toprule
\multirow{2}{*}{\textbf{Methods}} & \multicolumn{2}{c}{\textbf{ISIC}} & \multicolumn{2}{c}{\textbf{Chest-X}} & \multicolumn{2}{c}{\textbf{DeepGlobe}} & \multicolumn{2}{c}{\textbf{FSS-1000}} & \multicolumn{2}{c}{\textbf{Average}} \\
\cmidrule(lr){2-3} \cmidrule(lr){4-5} \cmidrule(lr){6-7} \cmidrule(lr){8-9} \cmidrule(lr){10-11}
& 1-shot & 5-shot & 1-shot & 5-shot & 1-shot & 5-shot & 1-shot & 5-shot & 1-shot & 5-shot \\
\midrule
\multicolumn{11}{@{}l}{\textit{Source-side pretraining only (no target retraining)}} \\
\midrule
PANet\cite{Wang2020PANet:Alignment} & 25.3 & 34.0 & 57.8 & 69.3 & 36.6 & 45.4 & 69.2 & 71.7 & 47.2 & 55.1 \\
RePRI\cite{Boudiaf2021RePRI} & 23.3 & 26.2 & 65.1 & 65.5 & 25.0 & 27.4 & 71.0 & 74.2 & 46.1 & 48.3 \\
DATO\cite{Li2025Dual-AgentSegmentation} & \textbf{68.8} & \underline{70.3} & 79.6 & 81.1 & 51.1 & 59.3 & 81.8 & 84.6 & \underline{70.3} & 73.8 \\
\midrule
\multicolumn{11}{@{}l}{\textit{Source-side pretraining and supervised target retraining}} \\
\midrule
PATNet\cite{Lei2024Cross-DomainSegmentation} & 41.2 & 53.6 & 66.6 & 70.2 & 37.9 & 43.0 & 78.6 & 81.2 & 56.1 & 62.0 \\
ABCDFSS\cite{Herzog2024AdaptSegmentation} & 45.7 & 53.3 & 79.8 & 81.4 & 42.6 & 49.0 & 74.6 & 74.6 & 60.7 & 65.0 \\
IFA\cite{Nie2024Cross-DomainMining} & \underline{66.3} & 69.8 & 74.0 & 74.6 & 50.6 & 58.8 & 80.1 & 82.4 & 67.8 & 71.4 \\
LoEC \cite{Liu2025TheSegmentation} & 52.9 & 62.4 & 83.9 & 84.1 & 42.1 & 51.5 & 81.1 & 83.7 & 65.0 & 70.4 \\
\midrule
\multicolumn{11}{@{}l}{\textit{DINOv3-based}} \\
\midrule
Matcher\tnote{*} \cite{Liu2023Matcher:Matching} & 38.68 & 46.85 & 75.86 & 81.07 & 46.85 & 53.73 & 83.39 & \underline{87.44} & 61.20 & 67.27 \\
GF-SAM\tnote{*} \cite{Zhang2024BridgeSemantically} & 49.13 & 56.91 & 43.37 & 42.63 & 48.75 & 57.86 & \textbf{86.51} & \textbf{87.57} & 56.94 & 61.24 \\
INSID3\tnote{\dag} \cite{CuttanoINSID3:DINOv3} & 55.40 & 62.60 & 77.30 & 77.80 & \underline{51.90} & 58.10 & 82.80 & 85.30 & 66.85 & 70.95 \\
RSRM\tnote{\dag} \cite{Sun2026Training-freeMatching}& 57.63 & 64.74 & \textbf{85.85} & \underline{87.05} & 50.76 & \underline{63.46} & 82.46 & 83.89 & 69.17 & 74.78 \\
HERA\tnote{\ddag} \cite{Ma2026SelectiveSegmentation} & 61.20 & \textbf{73.60} & \underline{85.80} & \textbf{87.90} & 44.60 & 63.40 & 81.60 & 86.70 & 68.30 & \textbf{77.90} \\
GRAFT (Ours) & 62.08 & 69.14 & 83.78 & 85.04 & \textbf{52.82} & \textbf{63.83} & \underline{85.21} & 86.76 & \textbf{70.97} & \underline{76.19} \\
\bottomrule
\end{tabular}
\begin{tablenotes}\footnotesize
\item[*] reproduced using DINOv3 (as reported in RSRM).
\item[\dag] Reproduced by us: we ran the authors' released code under the evaluation
protocol of Section~\ref{sec:exp}, rather than quoting their reported numbers. For
RSRM this yields a higher 1 \& 5 -shot result than the authors report
\item[\ddag] Not strictly training-free; requires test-time adaptation (involves gradient updates).
\item[] Values are given at the precision reported by their source; rows we reproduced
are given to two decimals. The ABCDFSS 5-shot average is as published by its
authors; its four per-benchmark cells as published average to $64.58$.
\end{tablenotes}
\end{threeparttable}
}
\end{table}
% ---------------------------------------------------------------------

Table~\ref{tab:cross_domain_fss} groups methods by the amount of optimisation
each is permitted. Restricted to the cohort that performs none of any kind, on
either the source or the target domain, GRAFT leads at both shot counts and
against every rival. Its 1-shot average of $70.97$~mIoU is ahead of RSRM by
$1.80$, INSID3 by $4.12$, Matcher by $9.77$ and GF-SAM by $14.03$; at 5-shot
the margins over the same four are $1.41$, $5.24$, $8.92$ and $14.95$. Because
Matcher and GF-SAM are reproduced on DINOv3, the comparison is
backbone-controlled and the ordering is not an artifact of feature quality. The
lead survives the removal of the training-free restriction as well: $70.97$ is
the best 1-shot figure in the table, ahead of DATO ($70.3$), the strongest
source-pretrained method, and of every method that retrains on the target
domain ($+3.17$ over IFA, $+5.97$ over LoEC). The single entry ahead of GRAFT
anywhere is HERA at 5-shot, and it is not strictly training-free: its $+9.60$
gain from 1-shot to 5-shot is obtained by gradient-based test-time adaptation,
which converts additional support into parameters. A purely inferential method
has no such mechanism, and GRAFT's $+5.22$ sits with the rest of the
training-free cohort (RSRM $+5.61$, GF-SAM $+4.30$, INSID3 $+4.10$).

The margin on the average is narrow; what makes it robust is visible only per
benchmark. Within the training-free cohort GRAFT is first outright on ISIC and
on DeepGlobe at both shot counts, and its worst placement across the eight
per-benchmark columns is third of five. No rival places better than fourth at
its worst, and three of the four fall to last place somewhere. Each purchases
strength on one domain with failure on another. GF-SAM takes both FSS-1000
columns and is last in the cohort on Chest-X, at $43.37$ and $42.63$, below
even the pre-DINOv3 PANet baseline. RSRM, the closest competitor overall, takes
both Chest-X columns but is last on both FSS-1000 columns and concedes $4.45$
and $4.40$ points on ISIC. Matcher trails GRAFT on ISIC by $23.40$ points.
Where GRAFT does not lead it is never far behind, at $2.07$ and $2.01$ points
from RSRM on Chest-X and $1.30$ from GF-SAM on FSS-1000 at 1-shot, and it is
the only method to top both DeepGlobe columns, the benchmark with the lowest
absolute scores in the suite and therefore the widest domain gap.

The way GF-SAM's margin varies is diagnostic of the underlying cause. On
FSS-1000, natural images drawn from SAM's own training distribution, its
attached mask decoder puts it $1.30$ and $0.81$ points ahead of GRAFT; on
Chest-X the same method is $40.41$ and $42.41$ points behind. A refinement
prior learned on natural images does not survive the shift that cross-domain
few-shot segmentation is constructed to measure, and under that shift the
decoder becomes a liability rather than an asset. GRAFT derives its refinement
from the geometry of the query's own feature field, so there is no prior to
transfer and nothing to break. Generalisation across heterogeneous targets is
what a mean over this suite is meant to reward, and worst-case placement is the
statistic that captures it.

\subsection{Ablation Studies}
\label{sec:disc:ablation}

% ---------------------------------------------------------------------
\begin{table}[htbp]
\centering
\caption{Component ablation across target domains. Cells are 1-shot / 5-shot mIoU.
The first three rows have the transductive stage \emph{disabled} and report the
read-out alone --- that is, the prototype-and-Gram classifier of
\cite{Zakir2026SemanticSelectionGap} --- and only the last row includes seeded label
propagation. On Chest-X every
row uses the $\max$ aggregator, per the exception noted in Table~\ref{tab:hparams},
which is why its baseline differs from the corresponding cell of
Table~\ref{tab:chestx_rcs_ablation}, where propagation is on throughout.}
\label{tab:ablation_study}
\begin{threeparttable}
\resizebox{\linewidth}{!}{%
\begin{tabular}{l ccccc}
\toprule
\textbf{Method} & \textbf{DeepGlobe} & \textbf{ISIC} & \textbf{Chest-X} & \textbf{FSS-1000} & \textbf{Average} \\
\midrule
Nearest prototype, no propagation (base) & 47.3 / 58.6 & 50.1 / 61.2 & 77.9 / 78.9 & 78.3 / 82.9 & 63.4 / 70.4 \\
+ RCS (first-order only)                & 50.4 / 62.0 & 51.9 / 63.4 & 79.1 / 80.2 & 81.9 / 85.1 & 65.8 / 72.7 \\
+ RCS (first \& second-order)           & 50.6 / 62.5 & 56.5 / 65.6 & 79.1 / 80.2 & 82.2 / 84.7 & 67.1 / 73.3 \\
+ RCS (full) + seeded label propagation & \textbf{52.8 / 63.8} & \textbf{62.1 / 69.1} & \textbf{83.8 / 85.0} & \textbf{85.2 / 86.8} & \textbf{71.0 / 76.2} \\
\bottomrule
\end{tabular}%
}
\end{threeparttable}
\end{table}
% ---------------------------------------------------------------------

Table~\ref{tab:ablation_study} removes each component of GRAFT in turn,
starting from a baseline that strips the method to its feature field alone:
query patch tokens are assigned to the nearest class prototype and nothing
else. The average improves monotonically at both shot counts,
$63.4 \rightarrow 65.8 \rightarrow 67.1 \rightarrow 71.0$ at 1-shot and
$70.4 \rightarrow 72.7 \rightarrow 73.3 \rightarrow 76.2$ at 5-shot, for totals
of $+7.6$ and $+5.8$ points with no component dead weight. The starting point
determines how those totals should be read. A nearest-prototype classifier over
frozen DINOv3 tokens already averages $63.4/70.4$, above both SAM-decoder
pipelines in Table~\ref{tab:cross_domain_fss} (Matcher at $61.20/67.27$, GF-SAM
at $56.94/61.24$) and above the retrained PATNet and ABCDFSS, so the gains are
measured on top of an already competitive predictor rather than against a weak
reference. They also contract as support grows, from $+7.6$ to $+5.8$, so the
machinery contributes most in exactly the regime where the support set is least
informative.

Seeded label propagation is the largest single contribution, worth $+3.9$ and
$+2.9$ points on the average, and the only component that improves every
benchmark at both shot counts: DeepGlobe $+2.2/+1.3$, ISIC $+5.6/+3.5$,
Chest-X $+4.7/+4.8$, FSS-1000 $+3.0/+2.1$. This is worth reading against
Section~\ref{sec:disc:nway}, where the same operator degrades as the number of
active classes grows. The two results are consistent rather than in tension:
propagation is strongest when the label set is binary and the graph has a
single decision to diffuse, and it is precisely the widening of that label set,
not any property of the diffusion itself, that erodes it under multi-class
episodes.

Adding the Gram map to the channel set is worth $+1.3$ and $+0.6$ points, but
that average conceals an unusually concentrated distribution. ISIC accounts for
$90\%$ of the 1-shot gain and $96\%$ of the 5-shot gain ($+4.6$ and $+2.2$
points on its own); DeepGlobe and FSS-1000 move by at most $0.5$ points in
either direction, and Chest-X does not move at all at either shot count. The
reading consistent with the data is that the quadratic form of
Eq.~\eqref{eq:quad} measures alignment with the second moment of a class rather
than with any one prototype direction, so it can add information only where a
class is poorly summarised by a small set of directions. Dermoscopic lesions,
which vary widely in colour, texture and border, are the case where that
condition holds; a lung field or a natural-image object is close enough to
unimodal that the first-order maps already exhaust the class summary. We
therefore present the second-order term as free when it is not needed and
substantial when it is, rather than as a uniform improvement.

% ---------------------------------------------------------------------
\begin{table}[htbp]
\centering
\caption{Chest-X aggregation ablation, arranged as a $2 \times 2$ factorial
over scoring family and aggregation operator. Cells are 1-shot / 5-shot mIoU and
\emph{all four include seeded label propagation}, so the bolded cell reproduces the
Chest-X entry of Table~\ref{tab:cross_domain_fss}.
The configuration used by GRAFT on Chest-X is shown in bold.}
\label{tab:chestx_rcs_ablation}
\begin{threeparttable}
\begin{tabular}{l cc}
\toprule
\textbf{Aggregation} & \textbf{Nearest prototype} & \textbf{RCS} \\
\midrule
$\max \times \operatorname{mean}$ & 53.43 / 50.64 & 53.15 / 51.07 \\
$\max$ only                       & 83.82 / 85.06 & \textbf{83.78 / 85.04} \\
\bottomrule
\end{tabular}
\begin{tablenotes}\footnotesize
\item Rows correspond to the \texttt{maxmean}/\texttt{rcs\_shift} and
\texttt{max}/\texttt{rcs\_max} configurations; the RCS column applies the unit
shift of Eq.~\eqref{eq:score} before aggregating. GRAFT uses
$\max \times \operatorname{mean}$ on all other benchmarks.
\end{tablenotes}
\end{threeparttable}
\end{table}
% ---------------------------------------------------------------------

Chest-X exposes one behaviour of the aggregation operator of
Eq.~\eqref{eq:score} that the other three benchmarks do not, and
Table~\ref{tab:chestx_rcs_ablation} isolates it as a $2 \times 2$ factorial
over scoring family and aggregation operator. The two factors separate cleanly.
Switching the aggregation from $\max \times \operatorname{mean}$ to $\max$
alone is worth $30.51$ points at 1-shot and $34.20$ at 5-shot, averaged over
both scoring families, whereas switching the scoring family with the
aggregation held fixed is worth $-0.16$ and $+0.21$. The entire Chest-X result
is therefore attributable to the aggregator, and RCS is indistinguishable from
the nearest-prototype baseline on this benchmark once the aggregator is fixed.
The component ablation already implies as much: on Chest-X the first-order term
adds only $1.2$ and $1.3$ points, the second-order term adds nothing, and the
bulk of the improvement over the baseline is supplied by propagation.

The failure also has a signature, and the signature is what justifies the
switch. The two $\max \times \operatorname{mean}$ configurations do not merely
score lower; they get \emph{worse} with more support, falling $2.79$ and $2.08$
points from 1-shot to 5-shot, while both $\max$ configurations improve by
$1.24$ and $1.26$. A method that degrades as it is given more supervision is
misbehaving rather than underperforming, and the mechanism follows from
Eq.~\eqref{eq:score}. The mean term rewards broad agreement across a class's
channel set. Where one class is homogeneous, as the background of a chest
radiograph is, every channel of that class responds on every one of its tokens
and its mean stays high; where the competing class is heterogeneous, only a
subset of channels responds at any token and its mean is diluted. The product
is then systematically biased toward the homogeneous class, and enlarging the
support set enlarges and diversifies the heterogeneous class's channel set,
deepening the dilution. This is exactly the observed reversal with shot count,
and taking the maximum alone removes the mean term and with it the bias.

Using a different aggregation on one benchmark nonetheless requires
justification. The switch is a property of the aggregator and not a tuning of
GRAFT, since Table~\ref{tab:chestx_rcs_ablation} shows it moves the
nearest-prototype baseline by the same $30$ points, and it is a single binary
choice between two operators rather than a swept hyperparameter. Most
importantly, its triggering condition is a property of the support statistics
rather than of test performance: the bias arises whenever the per-class channel
means are strongly separated, which is measurable from the support set alone
and without any target labels. We did not formalise that criterion into an
automatic selection rule in this work, and doing so, so that the aggregator is
chosen at inference rather than specified per benchmark, is the cleanest way to
close the gap.

\subsection{Backbone Scale}
\label{sec:disc:backbone}

\begin{table}[htbp]
\centering
\caption{GRAFT at two backbone scales, 1-shot mIoU, same episodes throughout.}
\label{tab:backbone}
\begin{tabular}{lcc}
\toprule
\textbf{Benchmark} & \textbf{ViT-B/16} & \textbf{ViT-L/16} \\
\midrule
DeepGlobe      & 52.82 & \textbf{52.93} \\
ISIC           & \textbf{62.08} & 59.69 \\
COCO-20$^i$ f0 & 49.48 & \textbf{50.13} \\
\midrule
Mean           & \textbf{54.79} & 54.25 \\
\bottomrule
\end{tabular}
\end{table}

A larger backbone does not account for the result, and does not improve it.
Table~\ref{tab:backbone} runs the identical pipeline on DINOv3 ViT-L/16: it is ahead by
$0.11$ on DeepGlobe and $0.65$ on COCO-20$^i$ fold~0 but behind by $2.39$ on ISIC,
averaging $0.54$ points worse across the three. We report ViT-B/16 throughout for that
reason rather than for cost. The transductive stage also transfers across scales, gaining
$+3.68$, $+5.05$ and $+2.47$ mIoU over the read-out at ViT-L against $+2.25$, $+5.53$ and
$+0.38$ at ViT-B --- positive at both scales on all three benchmarks, and if anything
larger at the larger scale. Whatever propagation supplies is therefore not a deficiency
of the smaller backbone that more capacity would remove.

\subsection{Sensitivity to the Transductive Hyperparameters}
\label{sec:disc:sens}

\begin{table}[htbp]
\centering
\caption{Sensitivity of the full method to each transductive parameter, 1-shot, one
lever moved at a time from the configuration of Table~\ref{tab:hparams}. Cells are
mIoU and, after the slash, the change against the adopted value (in bold).
$\sigma_s$ is an optional spatial kernel on the affinity, disabled by default.}
\label{tab:sensitivity}
\begin{tabular}{ll ccc}
\toprule
\textbf{Parameter} & \textbf{Value} & \textbf{DeepGlobe} & \textbf{ISIC} & \textbf{COCO f0} \\
\midrule
\multirow{4}{*}{$\alpha$}
 & 0.5           & 52.56 / $-0.26$ & 60.98 / $-1.10$ & 49.20 / $-0.28$ \\
 & 0.7           & 52.82 / $+0.01$ & 61.27 / $-0.81$ & 50.01 / $+0.53$ \\
 & \textbf{0.9}  & 52.82 / ---     & 62.08 / ---     & 49.48 / ---     \\
 & 0.99          & 51.52 / $-1.29$ & 52.23 / $-9.84$ & 44.00 / $-5.48$ \\
\midrule
\multirow{5}{*}{$\kappa$}
 & 5             & 52.73 / $-0.08$ & 61.45 / $-0.63$ & 50.43 / $+0.95$ \\
 & 10            & 52.88 / $+0.07$ & 61.82 / $-0.26$ & 50.23 / $+0.75$ \\
 & \textbf{20}   & 52.82 / ---     & 62.08 / ---     & 49.48 / ---     \\
 & 40            & 52.40 / $-0.42$ & 62.00 / $-0.07$ & 46.36 / $-3.13$ \\
 & 80            & 52.20 / $-0.61$ & 59.62 / $-2.46$ & 42.28 / $-7.20$ \\
\midrule
\multirow{3}{*}{$T$}
 & 10            & 52.81 / $-0.00$ & 62.01 / $-0.07$ & 49.39 / $-0.09$ \\
 & \textbf{50}   & 52.82 / ---     & 62.08 / ---     & 49.48 / ---     \\
 & 200           & 52.82 / $-0.00$ & 62.08 / $+0.00$ & 49.48 / $+0.00$ \\
\midrule
\multirow{3}{*}{$\beta$}
 & 1.0           & 52.72 / $-0.09$ & 61.90 / $-0.18$ & 48.97 / $-0.51$ \\
 & \textbf{2.0}  & 52.82 / ---     & 62.08 / ---     & 49.48 / ---     \\
 & 5.0           & 52.58 / $-0.23$ & 62.25 / $+0.17$ & 49.85 / $+0.37$ \\
\midrule
\multirow{2}{*}{$\sigma_s$}
 & \textbf{none} & 52.82 / ---     & 62.08 / ---     & 49.48 / ---     \\
 & 3.0           & 53.14 / $+0.33$ & 62.10 / $+0.02$ & 48.04 / $-1.44$ \\
\bottomrule
\end{tabular}
\end{table}

Table~\ref{tab:sensitivity} moves one transductive parameter at a time from the
configuration of Table~\ref{tab:hparams}, which was fixed on COCO-20$^i$ fold~0 and
never re-tuned. Three readings matter.

First, the adopted values are at or near the optimum on benchmarks they were not
selected on: no alternative improves the average of the three by more than $0.4$, and
most move it by less than $0.3$. Second, the two parameters the method is genuinely
sensitive to are $\alpha$ and $\kappa$, and both fail in the direction the design
predicts. At $\alpha = 0.99$ --- the value calibrated in the original label-spreading
setting for \emph{sparse} seeding --- the diffusion retains only $1\%$ seed weight and
overwrites the support-derived prior rather than regularising it, costing $9.84$ mIoU
on ISIC and $5.48$ on COCO-20$^i$. At $\kappa = 80$ the graph approaches the dense
limit and every token receives mass from every other, costing $7.20$ on COCO-20$^i$:
this is the leakage the sparsification of \eqref{eq:sparsify} exists to prevent.
Third, $T$ is not a tuned quantity at all --- $10$, $50$ and $200$ agree to two
decimals everywhere, so the iteration has converged and the choice is one of cost.

The spatial kernel is the one row that is not a clean win for the adopted setting: it
helps slightly on DeepGlobe ($+0.33$) and costs $1.44$ on COCO-20$^i$. We leave it
disabled because it adds a parameter that would have to be re-selected per domain for
no consistent gain, which is precisely the kind of transfer this paper is about.

\subsection{Inference Cost}
\label{sec:disc:cost}

A transductive method that inverts an $n \times n$ operator invites the assumption that
it is expensive. It is not. At $512 \times 512$ with patch size $16$ the graph has
$n = 1024$ nodes, so the affinity is a $1024 \times 1024$ matrix and the iteration of
\eqref{eq:lgc} is a sequence of sparse products. Averaged over the four target domains,
GRAFT segments an episode in $0.146$~s at a peak of $0.52$~GB: the encoder forward takes
$71\%$ of that, the read-out $16\%$, and the entire transductive stage --- two
propagation passes and the re-estimation between them --- $19$~ms, or $13\%$.

The hardware bounds the claim in the useful direction. These are wall-clock figures on a
\texttt{2g.20gb} MIG partition of one NVIDIA A100 80\,GB PCIe --- two of seven compute
slices and $20$\,GB of memory, roughly a quarter of the device --- under PyTorch $2.10$
with CUDA $12.8$, excluding one-off model loading. A whole A100 would be faster still,
and nothing in the pipeline needs more, since there are no gradients to store and no
second network to hold resident. We did not re-time the competing methods under our
harness, so the comparison is one of kind rather than degree: GRAFT's cost is one
ViT-B/16 forward over $1+Nk$ images plus $42$~ms, whereas Matcher
\cite{Liu2023Matcher:Matching} and GF-SAM \cite{Zhang2024BridgeSemantically}
additionally run SAM \cite{Kirillov2023SegmentAnything} and its mask decoder, and HERA
\cite{Ma2026SelectiveSegmentation} performs gradient-based adaptation per episode.

\subsection{Multi-class Episodes}
\label{sec:disc:nway}

\begin{figure}[htbp]
  \centering
  \includegraphics[width=1.0\linewidth]{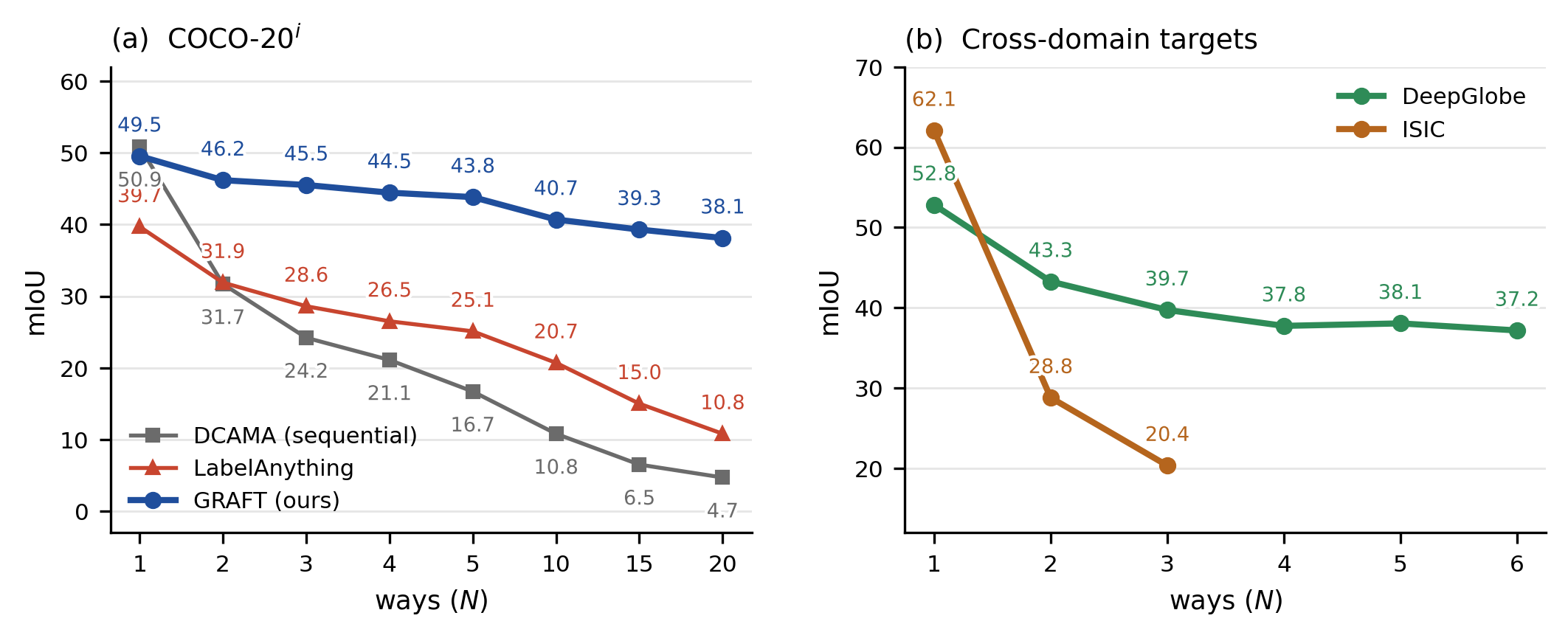}
  \caption{\textbf{$N$-way, 1-shot mIoU.} \textbf{(a)} COCO-20$^i$, mean of 4 folds at
  1000 episodes/fold, against the two published $N$-way sweeps. Ways are drawn at even
  spacing so the values remain legible; the tick labels give the true way counts.
  \textbf{The comparison is directional, not controlled.} DCAMA is a binary method
  with no native multi-class output; the curve shown is LabelAnything's adaptation of
  it, running it once per prompted class and merging, so only its one-way point is a
  result reported by DCAMA's authors. Most of its cells and LabelAnything's are read
  from a figure in \cite{DeMarinis2024LabelPrompts} that carries no numeric table, and
  the two evaluations do not share an episode sampler --- roughly half of
  LabelAnything's $N$-way queries are chosen to contain as many prompted classes as the
  data allows, whereas ours contain exactly one by construction, which biases their
  mIoU \emph{upward} relative to ours. \textbf{(b)} The cross-domain targets at every
  way their class counts permit, 600 episodes per point, with COCO-20$^i$ repeated for
  reference. We are not aware of published $N$-way results on these benchmarks, so no
  comparison is offered.}
  \label{fig:nway}
\end{figure}

Almost all few-shot segmentation is reported at one way. We also evaluate GRAFT in the
$N$-way setting, where the episode prompts $N$ classes at once and the segmenter must
separate them from one another as well as from background. Nothing about the method
changes: the label space is simply wider, and the same frozen pipeline runs unchanged.

Figure~\ref{fig:nway}a sets GRAFT against the two published $N$-way sweeps on
COCO-20$^i$. DCAMA \cite{Shi2022DenseSegmentation} is a binary method, so its curve is
LabelAnything's adaptation of it --- run once per prompted class and merged --- and only
its one-way point is a result its own authors report. At that one way it leads, at
$50.9$ against our $49.55$. It does not lead anywhere else: from two ways onward ours is the higher of
the three, and the three curves separate sharply. Across the full sweep to twenty ways
DCAMA falls $46.2$ points to $4.7$ and LabelAnything $28.9$ points to $10.8$, while
GRAFT gives up $11.4$ and retains $38.12$ --- more at twenty ways than either competitor
manages at three. Fitting nothing to the episode leaves nothing to overfit to its
particular label set, which is the most plausible reading of that flatness, though we
did not run the controlled experiment that would establish it. The comparison is
directional rather than controlled for the reasons given in the caption, and we do not
present it as a like-for-like measurement.

Figure~\ref{fig:nway}b reports the same sweep on the cross-domain targets, which to our
knowledge have not previously been evaluated $N$-way at all. We give the numbers so that
later work has something to compare against. The fall is steeper than on COCO-20$^i$ and
steepest on ISIC, where three dermoscopic lesion classes are close enough in appearance
that added ways act as near-duplicates of the target rather than as distinguishable
competitors; DeepGlobe, whose six land-cover classes are visually distinct, flattens
after three ways much as COCO-20$^i$ does. A single macro-averaged mIoU is a blunt
summary of an $N$-way experiment, since it mixes degradation of the prompted class with
false positives on classes absent from the query, and separating the two requires
diagnostics beyond the scope of this paper.

\section{Conclusion}
\label{sec:conclusion}

This work began from an asymmetry. Domain shift damages what a frozen backbone
can say about the relationship \emph{between} two images far more than what it
can say about the structure \emph{inside} one, because the latter judgement
never has to bridge two distributions. Training-free cross-domain few-shot
segmentation has been built almost entirely on the first kind of evidence.
GRAFT uses it only to seed, and lets the second kind decide: support prototypes
supply a dense score field over query patches, region class scoring sharpens it
with first- and second-order alignment to each class's support statistics, and
seeded label propagation diffuses the result over a graph of the query's own
patch affinities. Nothing is trained on either domain, and no mask decoder is
attached.

The design is competitive without being fragile. GRAFT averages $70.97$ and
$76.19$ mIoU at 1- and 5-shot, the strongest training-free results we are aware
of, and its 1-shot average leads every method in our comparison including those
that retrain on the target domain. The margin on that average is narrow, and
Section~\ref{sec:disc:binary_cdfss} shows what makes it hold: every rival
purchases strength on one target with failure on another, while GRAFT is the
only method in the training-free cohort with no weak domain. The ablation
assigns the largest single share of this performance to propagation, which is
also the only component that improves every benchmark at both shot counts.

The multi-class results point the same way. Asked to separate up to twenty prompted
classes at once on COCO-20$^i$, GRAFT gives up $11.4$ mIoU across that twentyfold
increase and retains $38.12$, where over the same sweep the published curves for
trained methods lose $46.2$ and $28.9$ points and end at $4.7$ and $10.8$. Fitting nothing to the episode leaves nothing to
overfit to its particular label set, which is the most plausible reading of that
flatness, although establishing it would require a controlled experiment we did not
run. We also report $N$-way results on the cross-domain targets, which to our knowledge
have not been evaluated in this setting before and where the fall is considerably
steeper.

Three limitations bound these claims. First, the propagation operator is
class-agnostic: affinity is computed over features rather than over the label set, so
each added way widens the set of labels a patch can be pulled toward without supplying
the graph any evidence for choosing among them, and the multi-class results of
Section~\ref{sec:disc:nway} are correspondingly weaker than the binary ones. Gating
diffusion on class-conditional confidence, or confining it to a per-class trust region,
is the most concrete extension this opens. Second, the aggregation operator used on Chest-X differs from that used
elsewhere. The triggering condition is measurable from the support set alone
and without target labels, but we did not formalise it into an automatic
selection rule, and doing so would remove the only per-benchmark choice in the
method. Third, GRAFT gains $5.22$ points from 1-shot to 5-shot, in line with
the training-free cohort but well short of methods that convert additional
support into parameters through test-time adaptation. Extracting more from the
support set at inference, without reintroducing optimisation, remains open.

What the results suggest more broadly is that the intrinsic structure of a
frozen feature field is a stronger asset under domain shift than the field's
cross-image correspondences, and that a good deal of what looks like
degradation under multi-class evaluation is an accounting convention rather
than a property of the segmenter. Both observations are independent of GRAFT,
and we expect both to transfer.

% Numbered list
% Use the style of numbering in square brackets.
% If nothing is used, default style will be taken.
%\begin{enumerate}[a)]
%\item 
%\item 
%\item 
%\end{enumerate}  

% Unnumbered list
%\begin{itemize}
%\item 
%\item 
%\item 
%\end{itemize}  

% Description list
%\begin{description}
%\item[]
%\item[] 
%\item[] 
%\end{description}  

%%\clearpage %%Remove this from your manuscript

% Uncomment and use as the case may be
%\begin{theorem} 
%\end{theorem}

% Uncomment and use as the case may be
%\begin{lemma} 
%\end{lemma}

%% The Appendices part is started with the command \appendix;
%% appendix sections are then done as normal sections
%% \appendix

%%\section{}\label{}
\section*{Declaration of generative AI and AI-assisted technologies in the writing process}
During the preparation of this work the authors used Anthropic's Claude in order to
draft and edit sections of the manuscript, and to assist in producing the analysis
scripts and figures reported here. After using this tool, the authors reviewed and
edited the content as needed and take full responsibility for the content of the
publication.

\section*{Declaration of competing interest}
The authors declare that they have no known competing financial interests or personal
relationships that could have appeared to influence the work reported in this paper.

\section*{Data availability}
All datasets used in this study are publicly available benchmarks and are cited in
Section~\ref{sec:exp}. Code to reproduce the results is available at
\url{https://github.com/hussni0997/GRAFT}.

\section*{Acknowledgements}
ETWH gratefully acknowledges funding from the Yayasan Universiti Teknologi PETRONAS (YUTP) Fundamental Research Grant under award number 015LC0-403.

% To print $the credit authorship contribution details

\section*{CRediT authorship contribution statement}
\textbf{Hussni Mohd Zakir:} Conceptualization, Methodology, Investigation, Data Curation, Validation, Software, Visualization, Writing - Original Draft, Review \& Editing.
\textbf{Eric Tatt Wei Ho:} Conceptualization, Supervision, Writing - Review \& Editing.

\bibliographystyle{plainnat}
\bibliography{references,references_manual}

\begin{thebibliography}{34}
\providecommand{\natexlab}[1]{#1}
\providecommand{\url}[1]{\texttt{#1}}
\expandafter\ifx\csname urlstyle\endcsname\relax
  \providecommand{\doi}[1]{doi: #1}\else
  \providecommand{\doi}{doi: \begingroup \urlstyle{rm}\Url}\fi

\bibitem[Boudiaf et~al.(2021)Boudiaf, Kervadec, Masud, Piantanida, Ben~Ayed,
  and Dolz]{Boudiaf2021RePRI}
Malik Boudiaf, Hoel Kervadec, Ziko~Imtiaz Masud, Pablo Piantanida, Ismail
  Ben~Ayed, and Jose Dolz.
\newblock Few-shot segmentation without meta-learning: A good transductive
  inference is all you need?
\newblock In \emph{Proceedings of the IEEE/CVF Conference on Computer Vision
  and Pattern Recognition (CVPR)}, pages 13979--13988, 2021.

\bibitem[Candemir et~al.(2014)Candemir, Jaeger, Palaniappan, Musco, Singh, Xue,
  Karargyris, Antani, Thoma, and McDonald]{Candemir2014LungRegistration}
Sema Candemir, Stefan Jaeger, Kannappan Palaniappan, Jonathan~P. Musco,
  Rahul~K. Singh, Zhiyun Xue, Alexandros Karargyris, Sameer Antani, George
  Thoma, and Clement~J. McDonald.
\newblock {Lung segmentation in chest radiographs using anatomical atlases with
  nonrigid registration}.
\newblock \emph{IEEE Transactions on Medical Imaging}, 33\penalty0
  (2):\penalty0 577--590, 2 2014.
\newblock ISSN 02780062.
\newblock \doi{10.1109/TMI.2013.2290491}.

\bibitem[Codella et~al.(2019)Codella, Rotemberg, Tschandl, Celebi, Dusza,
  Gutman, Helba, Kalloo, Liopyris, Marchetti, Kittler, and
  Halpern]{Codella2019SkinISIC}
Noel Codella, Veronica Rotemberg, Philipp Tschandl, M.~Emre Celebi, Stephen
  Dusza, David Gutman, Brian Helba, Aadi Kalloo, Konstantinos Liopyris, Michael
  Marchetti, Harald Kittler, and Allan Halpern.
\newblock {Skin Lesion Analysis Toward Melanoma Detection 2018: A Challenge
  Hosted by the International Skin Imaging Collaboration (ISIC)}.
\newblock \emph{ArXiv}, 2 2019.
\newblock \doi{10.48550/arXiv.1902.03368}.
\newblock URL \url{http://arxiv.org/abs/1902.03368}.

\bibitem[Cuttano et~al.()Cuttano, Trivigno, Reich, Cremers, Masone, Roth,
  di~Torino, Darmstadt, and Munich]{CuttanoINSID3:DINOv3}
Claudia Cuttano, Gabriele Trivigno, Christoph Reich, Daniel Cremers, Carlo
  Masone, Stefan Roth, Politecnico di~Torino, Tu~Darmstadt, and Tu~Munich.
\newblock {INSID3: Training-Free In-Context Segmentation with DINOv3}.
\newblock Technical report.
\newblock URL \url{https://visinf.github.io/INSID3}.

\bibitem[Darcet et~al.()Darcet, Oquab, Mairal, and
  Bojanowski]{DarcetVISIONREGISTERS}
Timothée Darcet, Maxime Oquab, Julien Mairal, and Piotr Bojanowski.
\newblock {VISION TRANSFORMERS NEED REGISTERS}.
\newblock Technical report.

\bibitem[De~Marinis et~al.(2024)De~Marinis, Fanelli, Scaringi, Colonna,
  Fiameni, Vessio, and Castellano]{DeMarinis2024LabelPrompts}
Pasquale De~Marinis, Nicola Fanelli, Raffaele Scaringi, Emanuele Colonna,
  Giuseppe Fiameni, Gennaro Vessio, and Giovanna Castellano.
\newblock {Label Anything: Multi-Class Few-Shot Semantic Segmentation with
  Visual Prompts}.
\newblock \emph{ArXiv}, 7 2024.
\newblock \doi{10.48550/arXiv.2407.02075}.
\newblock URL \url{http://arxiv.org/abs/2407.02075}.

\bibitem[Demir et~al.(2018)Demir, Koperski, Lindenbaum, Pang, Huang, Basu,
  Hughes, Tuia, and Raskar]{Demir2018DeepGlobeImages}
Ilke Demir, Krzysztof Koperski, David Lindenbaum, Guan Pang, Jing Huang, Saikat
  Basu, Forest Hughes, Devis Tuia, and Ramesh Raskar.
\newblock {DeepGlobe 2018: A Challenge to Parse the Earth through Satellite
  Images}.
\newblock In \emph{2018 IEEE/CVF Conference on Computer Vision and Pattern
  Recognition (CVPR)}, 5 2018.
\newblock \doi{10.1109/CVPRW.2018.00031}.
\newblock URL \url{http://arxiv.org/abs/1805.06561
  http://dx.doi.org/10.1109/CVPRW.2018.00031}.

\bibitem[Fan et~al.()Fan, Pei, Tai, and Tang]{FanSelf-SupportSegmentation}
Qi~Fan, Wenjie Pei, Yu-Wing Tai, and Chi-Keung Tang.
\newblock {Self-Support Few-Shot Semantic Segmentation}.
\newblock Technical report.
\newblock URL \url{https://github.com/fanq15/SSP.}

\bibitem[Herzog(2024)]{Herzog2024AdaptSegmentation}
Jonas Herzog.
\newblock {Adapt Before Comparison: A New Perspective on Cross-Domain Few-Shot
  Segmentation}.
\newblock In \emph{2024 IEEE/CVF Conference on Computer Vision and Pattern
  Recognition (CVPR)}, 2024.
\newblock \doi{10.1109/CVPR52733.2024.02228}.
\newblock URL \url{https://github.com/Vision-Kek/ABCDFSS.}

\bibitem[Kirillov et~al.(2023)Kirillov, Mintun, Ravi, Mao, Rolland, Gustafson,
  Xiao, Whitehead, Berg, Lo, Doll{\'{a}}r, and
  Girshick]{Kirillov2023SegmentAnything}
Alexander Kirillov, Eric Mintun, Nikhila Ravi, Hanzi Mao, Chloe Rolland, Laura
  Gustafson, Tete Xiao, Spencer Whitehead, Alexander~C. Berg, Wan~Yen Lo, Piotr
  Doll{\'{a}}r, and Ross Girshick.
\newblock {Segment Anything}.
\newblock In \emph{Proceedings of the IEEE International Conference on Computer
  Vision}, pages 3992--4003. Institute of Electrical and Electronics Engineers
  Inc., 2023.
\newblock ISBN 9798350307184.
\newblock \doi{10.1109/ICCV51070.2023.00371}.

\bibitem[Lei et~al.(2024)Lei, Zhang, He, Chen, Du, and
  Lu]{Lei2024Cross-DomainSegmentation}
Shuo Lei, Xuchao Zhang, Jianfeng He, Fanglan Chen, Bowen Du, and Chang-Tien Lu.
\newblock {Cross-Domain Few-Shot Semantic Segmentation}.
\newblock In \emph{IJCAI '24: Proceedings of the Thirty-Third International
  Joint Conference on Artificial Intelligence}, pages 641--649, 8 2024.
\newblock \doi{10.24963/ijcai.2024/71}.
\newblock URL \url{https://github.com/slei109/PATNet}.

\bibitem[Li et~al.(2021)Li, Jampani, Sevilla-Lara, Sun, Kim, and
  Kim]{Li2021AdaptiveSegmentation}
Gen Li, Varun Jampani, Laura Sevilla-Lara, Deqing Sun, Jonghyun Kim, and
  Joongkyu Kim.
\newblock {Adaptive Prototype Learning and Allocation for Few-Shot
  Segmentation}.
\newblock In \emph{2021 IEEE/CVF Conference on Computer Vision and Pattern
  Recognition (CVPR)}, 2021.
\newblock \doi{10.1109/CVPR46437.2021.00823}.
\newblock URL \url{https://git.io/ASGNet.}

\bibitem[Li et~al.(2020)Li, Wei, Chen, Tai, and
  Tang]{Li2020FSS-1000:Segmentation}
Xiang Li, Tianhan Wei, Yau~Pun Chen, Yu-Wing Tai, and Chi-Keung Tang.
\newblock {FSS-1000: A 1000-Class Dataset for Few-Shot Segmentation}.
\newblock In \emph{2020 IEEE/CVF Conference on Computer Vision and Pattern
  Recognition (CVPR)}, 2020.
\newblock \doi{10.1109/CVPR42600.2020.00294}.
\newblock URL \url{http://arxiv.org/abs/1907.12347
  http://dx.doi.org/10.1109/CVPR42600.2020.00294}.

\bibitem[Li et~al.(2025)Li, Wang, Li, Zhang, and
  Liu]{Li2025Dual-AgentSegmentation}
Zhaoyang Li, Yuan Wang, Wangkai Li, Tianzhu Zhang, and Xiang Liu.
\newblock {Dual-Agent Optimization framework for Cross-Domain Few-Shot
  Segmentation}.
\newblock pages 9849--9859. Institute of Electrical and Electronics Engineers
  (IEEE), 8 2025.
\newblock \doi{10.1109/cvpr52734.2025.00920}.

\bibitem[Liu et~al.(2023)Liu, Zhu, Li, Chen, Wang, and
  Shen]{Liu2023Matcher:Matching}
Yang Liu, Muzhi Zhu, Hengtao Li, Hao Chen, Xinlong Wang, and Chunhua Shen.
\newblock {Matcher: Segment Anything with One Shot Using All-Purpose Feature
  Matching}.
\newblock \emph{ArXiv}, 5 2023.
\newblock \doi{10.48550/arXiv.2305.13310}.
\newblock URL \url{http://arxiv.org/abs/2305.13310}.

\bibitem[Liu et~al.(2022)Liu, Liu, Yao, and
  Han]{Liu2022IntermediateSegmentation}
Yuanwei Liu, Nian Liu, Xiwen Yao, and Junwei Han.
\newblock {Intermediate Prototype Mining Transformer for Few-Shot Semantic
  Segmentation}.
\newblock In \emph{NIPS'22: Proceedings of the 36th International Conference on
  Neural Information Processing Systems}, pages 38020--38031, New Orleans, LA,
  USA, 2022. Curran Associates Inc.
\newblock ISBN 9781713871088.
\newblock \doi{10.5555/3600270.3603025}.
\newblock URL \url{https://github.com/LIUYUANWEI98/IPMT}.

\bibitem[Liu et~al.(2025)Liu, Zou, Li, and Li]{Liu2025TheSegmentation}
Yuhan Liu, Yixiong Zou, Yuhua Li, and Ruixuan Li.
\newblock {The Devil is in Low-Level Features for Cross-Domain Few-Shot
  Segmentation}.
\newblock In \emph{Proceedings of the IEEE Computer Society Conference on
  Computer Vision and Pattern Recognition}, pages 4618--4627. IEEE Computer
  Society, 2025.
\newblock \doi{10.1109/CVPR52734.2025.00435}.

\bibitem[Ma et~al.(2026)Ma, Xiang, Li, Fan, and
  Gao]{Ma2026SelectiveSegmentation}
Junyuan Ma, Xunzhi Xiang, Wenbin Li, Qi~Fan, and Yang Gao.
\newblock {Selective, Regularized, and Calibrated: Harnessing Vision Foundation
  Models for Cross-Domain Few-Shot Semantic Segmentation}.
\newblock In \emph{Proceedings of the IEEE Computer Society Conference on
  Computer Vision and Pattern Recognition}, 2026.

\bibitem[Melas-Kyriazi et~al.(2022)Melas-Kyriazi, Rupprecht, Laina, and
  Vedaldi]{Melas-Kyriazi2022DeepLocalization}
Luke Melas-Kyriazi, Christian Rupprecht, Iro Laina, and Andrea Vedaldi.
\newblock {Deep Spectral Methods: A Surprisingly Strong Baseline for
  Unsupervised Semantic Segmentation and Localization}.
\newblock In \emph{Proceedings of the IEEE Computer Society Conference on
  Computer Vision and Pattern Recognition}, volume 2022-June, pages 8354--8365.
  IEEE Computer Society, 2022.
\newblock ISBN 9781665469463.
\newblock \doi{10.1109/CVPR52688.2022.00818}.

\bibitem[Mohd~Zakir and Ho(2026)]{Zakir2026SemanticSelectionGap}
Hussni Mohd~Zakir and Eric Tatt~Wei Ho.
\newblock Revealing the semantic selection gap in {DINOv3} through
  training-free few-shot segmentation.
\newblock \emph{arXiv preprint arXiv:2602.07550}, 2026.

\bibitem[Nie et~al.(2024)Nie, Xing, Zhang, Yan, Xiao, Tan, Kot, and
  Lu]{Nie2024Cross-DomainMining}
Jiahao Nie, Yun Xing, Gongjie Zhang, Pei Yan, Aoran Xiao, Yap~Peng Tan, Alex~C.
  Kot, and Shijian Lu.
\newblock {Cross-Domain Few-Shot Segmentation via Iterative Support-Query
  Correspondence Mining}.
\newblock In \emph{Proceedings of the IEEE Computer Society Conference on
  Computer Vision and Pattern Recognition}, pages 3380--3390. IEEE Computer
  Society, 2024.
\newblock ISBN 9798350353006.
\newblock \doi{10.1109/CVPR52733.2024.00325}.

\bibitem[Oquab et~al.(2023)Oquab, Darcet, Moutakanni, Vo, Szafraniec, Khalidov,
  Fernandez, Haziza, Massa, El-Nouby, Assran, Ballas, Galuba, Howes, Huang, Li,
  Misra, Rabbat, Sharma, Synnaeve, Xu, Jegou, Mairal, Labatut, Joulin, and
  Bojanowski]{Oquab2023DINOv2:Supervision}
Maxime Oquab, Timothée Darcet, Théo Moutakanni, Huy Vo, Marc Szafraniec,
  Vasil Khalidov, Pierre Fernandez, Daniel Haziza, Francisco Massa, Alaaeldin
  El-Nouby, Mahmoud Assran, Nicolas Ballas, Wojciech Galuba, Russell Howes,
  Po-Yao Huang, Shang-Wen Li, Ishan Misra, Michael Rabbat, Vasu Sharma, Gabriel
  Synnaeve, Hu~Xu, Hervé Jegou, Julien Mairal, Patrick Labatut, Armand Joulin,
  and Piotr Bojanowski.
\newblock {DINOv2: Learning Robust Visual Features without Supervision}.
\newblock \emph{ArXiv}, 4 2023.
\newblock \doi{10.48550/arXiv.2304.07193}.
\newblock URL \url{https://arxiv.org/pdf/2304.07193}.

\bibitem[Shaban et~al.(2017)Shaban, Bansal, Liu, Essa, and
  Boots]{Shaban2017One-ShotSegmentation}
Amirreza Shaban, Shray Bansal, Zhen Liu, Irfan Essa, and Byron Boots.
\newblock {One-Shot Learning for Semantic Segmentation}.
\newblock In \emph{British Machine Vision Conference 2017}, 9 2017.
\newblock \doi{10.5244/C.31.167}.
\newblock URL \url{http://arxiv.org/abs/1709.03410}.

\bibitem[Shi et~al.(2022)Shi, Wei, Zhang, Lu, Ning, Chen, Ma, and
  Zheng]{Shi2022DenseSegmentation}
Xinyu Shi, Dong Wei, Yu~Zhang, Donghuan Lu, Munan Ning, Jiashun Chen, Kai Ma,
  and Yefeng Zheng.
\newblock {Dense Cross-Query-and-Support Attention Weighted Mask Aggregation
  for Few-Shot Segmentation}.
\newblock In \emph{ECCV 2022: 17th European Conference}, pages 151--168, Tel
  Aviv, Israel, 10 2022.
\newblock ISBN 978-3-031-20043-4.
\newblock \doi{10.1007/978-3-031-20044-1{\_}9}.
\newblock URL \url{https://doi.org/10.1007/978-3-031-20044-1_9}.

\bibitem[Sim{\'{e}}oni et~al.(2025)Sim{\'{e}}oni, Vo, Seitzer, Baldassarre,
  Oquab, Jose, Khalidov, Szafraniec, Yi, Ramamonjisoa, Massa, Haziza,
  Wehrstedt, Wang, Darcet, Moutakanni, Sentana, Roberts, Vedaldi, Tolan,
  Brandt, Couprie, Mairal, J{\'{e}}gou, Labatut, and
  Bojanowski]{Simeoni2025DINOv3}
Oriane Sim{\'{e}}oni, Huy~V. Vo, Maximilian Seitzer, Federico Baldassarre,
  Maxime Oquab, Cijo Jose, Vasil Khalidov, Marc Szafraniec, Seungeun Yi,
  Michaël Ramamonjisoa, Francisco Massa, Daniel Haziza, Luca Wehrstedt,
  Jianyuan Wang, Timothée Darcet, Théo Moutakanni, Leonel Sentana, Claire
  Roberts, Andrea Vedaldi, Jamie Tolan, John Brandt, Camille Couprie, Julien
  Mairal, Hervé J{\'{e}}gou, Patrick Labatut, and Piotr Bojanowski.
\newblock {DINOv3}.
\newblock \emph{Transactions on Machine Learning Research}, 8 2025.
\newblock URL \url{http://arxiv.org/abs/2508.10104}.

\bibitem[Sun et~al.(2026)Sun, Ren, and Zhang]{Sun2026Training-freeMatching}
Sujun Sun, Mingwu Ren, and Haofeng Zhang.
\newblock {Training-free Cross-domain Few-shot Segmentation via Robust Semantic
  Representation and Matching}.
\newblock 6 2026.
\newblock URL \url{http://arxiv.org/abs/2606.24297}.

\bibitem[Tian et~al.(2022)Tian, Zhao, Shu, Yang, Li, and
  Jia]{Tian2022PriorSegmentation}
Zhuotao Tian, Hengshuang Zhao, Michelle Shu, Zhicheng Yang, Ruiyu Li, and Jiaya
  Jia.
\newblock {Prior Guided Feature Enrichment Network for Few-Shot Segmentation}.
\newblock \emph{IEEE Transactions on Pattern Analysis and Machine
  Intelligence}, 44\penalty0 (2):\penalty0 1050--1065, 2 2022.
\newblock ISSN 19393539.
\newblock \doi{10.1109/TPAMI.2020.3013717}.

\bibitem[Wang et~al.(2020)Wang, Liew, Zou, Zhou, and
  Feng]{Wang2020PANet:Alignment}
Kaixin Wang, Jun~Hao Liew, Yingtian Zou, Daquan Zhou, and Jiashi Feng.
\newblock {PANet: Few-Shot Image Semantic Segmentation with Prototype
  Alignment}.
\newblock 2 2020.
\newblock URL \url{http://arxiv.org/abs/1908.06391}.

\bibitem[Yan et~al.(2025)Yan, Zhuang, Zhao, Shao, and
  Han]{Yan2025CAMSNet:Block}
Jingjing Yan, Xuyang Zhuang, Xuezhuan Zhao, Xiaoyan Shao, and Jiaqi Han.
\newblock {CAMSNet: Few-Shot Semantic Segmentation via Class Activation Map and
  Self-Cross Attention Block}.
\newblock \emph{Computers, Materials and Continua}, 82\penalty0 (3):\penalty0
  5363--5386, 2025.
\newblock ISSN 15462226.
\newblock \doi{10.32604/cmc.2025.059709}.

\bibitem[Zhang et~al.(2024)Zhang, Gao, Jiao, Liu, and
  Wei]{Zhang2024BridgeSemantically}
Anqi Zhang, Guangyu Gao, Jianbo Jiao, Chi~Harold Liu, and Yunchao Wei.
\newblock {Bridge the Points: Graph-based Few-shot Segment Anything
  Semantically}.
\newblock In \emph{Advances in Neural Information Processing Systems 37
  (NeurIPS 2024)}, 2024.
\newblock \doi{10.48550/arXiv.2410.06964}.
\newblock URL \url{https://andyzaq.github.io/GF-SAM/.}

\bibitem[Zhang et~al.(2019)Zhang, Lin, Liu, Yao, and Shen]{Zhang_2019_CVPR}
Chi Zhang, Guosheng Lin, Fayao Liu, Rui Yao, and Chunhua Shen.
\newblock Canet: Class-agnostic segmentation networks with iterative refinement
  and attentive few-shot learning.
\newblock In \emph{Proceedings of the IEEE/CVF Conference on Computer Vision
  and Pattern Recognition (CVPR)}, June 2019.

\bibitem[Zhang et~al.(2022)Zhang, Sun, Yang, and
  Chen]{Zhang2022Feature-ProxySegmentation}
Jian-Wei Zhang, Yifan Sun, Yi~Yang, and Wei Chen.
\newblock {Feature-Proxy Transformer for Few-Shot Segmentation}.
\newblock In \emph{NIPS'22: Proceedings of the 36th International Conference on
  Neural Information Processing Systems}. Curran Associates Inc., 2022.
\newblock ISBN 9781713871088.
\newblock URL \url{https://github.com/Jarvis73/FPTrans.}

\bibitem[Zhang et~al.(2023)Zhang, Jiang, Guo, Yan, Pan, Ma, Dong, Gao, and
  Li]{Zhang2023PersonalizeShot}
Renrui Zhang, Zhengkai Jiang, Ziyu Guo, Shilin Yan, Junting Pan, Xianzheng Ma,
  Hao Dong, Peng Gao, and Hongsheng Li.
\newblock {Personalize Segment Anything Model with One Shot}.
\newblock \emph{ArXiv}, 5 2023.
\newblock \doi{10.48550/arXiv.2305.03048}.
\newblock URL \url{http://arxiv.org/abs/2305.03048}.

\bibitem[Zhou et~al.(2003)Zhou, Bousquet, Lal, Weston, and
  Sch{\"o}lkopf]{ZhouLearningConsistency}
Dengyong Zhou, Olivier Bousquet, Thomas~Navin Lal, Jason Weston, and Bernhard
  Sch{\"o}lkopf.
\newblock Learning with local and global consistency.
\newblock In \emph{Advances in Neural Information Processing Systems
  (NeurIPS)}, volume~16, pages 321--328, 2003.

\end{thebibliography}

\end{document}